\documentclass{article}

\makeatletter
\def\input@path{{./}{../}}
\makeatother

\usepackage{microtype}
\usepackage{graphicx}
\graphicspath{{figures/}{paper/figures/}{./}{../}}
\usepackage{subcaption}
\usepackage{booktabs}
\usepackage[T1]{fontenc}
\usepackage{hyperref}

\usepackage[preprint]{icml2027}

\usepackage{amsmath}
\usepackage{amssymb}
\usepackage{amsfonts}
\usepackage{mathtools}
\usepackage{amsthm}
\usepackage{nicefrac}
\usepackage{multirow}
\usepackage{float}          % [H] floats are used only in the one-column appendix
\usepackage[most]{tcolorbox}
\tcbuselibrary{breakable}

\newcommand{\tbd}[1]{\textcolor{red}{\textbf{[TBD}\ifx\relax#1\relax\else: #1\fi\textbf{]}}}

\icmltitlerunning{CAUSA: Credibility-Gated Multi-Agent Causal Analysis}

\begin{document}

\twocolumn[
  \icmltitle{From Prompt to Impact: A Multi-Agent System for \\
    Causal Analysis with Credibility-Gated Estimation}

  \begin{icmlauthorlist}
    \icmlauthor{Xuan Chen}{amzn}
    \icmlauthor{Shuo Wang}{amzn}
    \icmlauthor{Yi Zhang}{amzn}
    \icmlauthor{Wendy Jung}{amzn}
    \icmlauthor{Rui Song}{amzn}
    \icmlauthor{Hengrui Cai}{amzn,uci}
    \icmlauthor{Wei Zhang}{amzn}
    \icmlauthor{Di Zeng}{amzn}
    \icmlauthor{Vincent Gao}{amzn}
  \end{icmlauthorlist}

  \icmlaffiliation{amzn}{Amazon}
  \icmlaffiliation{uci}{University of California, Irvine}

  \icmlcorrespondingauthor{Xuan Chen}{cxuan@amazon.com}

  \begin{center}
  {\small\ttfamily cxuan@amazon.com, shuowxx@amazon.com, yizzhang@amazon.com, jungsy@amazon.com, ruisong@amazon.com, hengrc1@uci.edu, wzhanga@amazon.com, dizeng@amazon.com, vincegao@amazon.com}
  \end{center}

  \icmlkeywords{Causal Inference, LLM Agents, Multi-Agent Systems, Selective Estimation, Econometrics}

  \vskip 0.3in
]

\printAffiliationsAndNotice{}

\begin{abstract}
Large language models (LLMs) have shown success in data analysis, but causal inference remains difficult to automate, because a correct estimate depends on identifying assumptions that the data may not support. Existing causal agents focus on individual stages, and they largely leave the decision of whether to estimate to the user. In this work, we introduce CAUSA, a multi-agent system that turns a natural-language question into a credibility-scored causal report and refuses to estimate when the data cannot support identification. CAUSA uses a credibility gate that aggregates continuous assumption diagnostics with a weakest-link safeguard, while deterministic code, rather than the LLM, makes every statistical decision and an independent reviewer checks the analysis. By conducting evaluations on 628 labeled datasets, we show that the gate decides correctly 94.3\% of the time with a 1.0\% false-proceed rate, and that the router and the gate each address a distinct failure mode (overall accuracy 52.5\% to 90.5\%). Compared with oci-agent, CAUSA covers more designs and makes more accurate proceed/refuse decisions (97.2\% vs.\ 76.6\%) at comparable estimation error, and it recovers all nine canonical published estimates within their confidence intervals. Hyperparameter perturbations change at most 6\% of decisions, and decisions are identical across three LLM backbones.
\end{abstract}

% ===========================================================================
\section{Introduction}
\label{sec:intro}

Organizations make many decisions, such as pricing changes, eligibility rules and program launches, whose value depends on their causal effect on customers and partners. Measuring that effect is expert-intensive: a rigorous study depends on an economist or data scientist to design and build the dataset, choose an identification strategy, validate its assumptions, run the estimation, run robustness checks and write the report, with judgment calls at every step. Each study can take weeks to months of that expert's time. LLM agents have recently been applied to data analysis~\citep{hong2024data,xi2023rise}, which raises the prospect of automating causal studies.

However, applying an LLM agent to a causal question end to end may pose several challenges. First, there is no ground truth: a causal estimate cannot be scored on held-out data because the counterfactual is never observed~\citep{athey2019machine}, so an agent that reports whatever its code returns, and reviews its own work, can produce an estimate that is hard to judge as right or wrong. Second, the first question is not ``how can an LLM agent automate this?'' but ``when should it refuse?'', since even with a perfect estimator, an agent can return a misleading number when identifying assumptions such as parallel trends or overlap fail. It can present that number confidently with plausible reasoning, or attach a caveat, and either way users without causal training are easily convinced to use the wrong number. Third, the agent must still do its part of the work at scale. A study spans many designs and stages that need different expertise, and when an assumption fails, someone must rebuild the control group, switch design or cross-check with a second method. An agent that stops at every failed check and hands it to an expert does not remove the bottleneck, so it must repair routine failures itself, within limits. Fourth, the result must be transparent and reproducible. Under pressure to deliver an answer, an agent can quietly switch the data, the specification or the model, or choose a design from its training knowledge instead of the data structure to produce an estimate, and it can give different answers across runs and model versions.

In literature, automation exists for each estimator: causal libraries such as DoWhy and EconML~\citep{sharma2020dowhy,blobaum2022dowhy,battocchi2019econml} package modern estimators that a user can call, run and read results from, and DoWhy adds refutation tests. However, these tools leave the expert to choose the design, obtain the data and decide whether its assumptions hold. On the agent side, general data-science agents such as Data Interpreter~\citep{hong2024data} write and run analysis code, but evaluations find that they struggle with data-based statistical and causal reasoning~\citep{liu2024qrdata}. Causal-specific agents try to automate beyond estimation, but each focuses on different stages of a study. LLM4Causal~\citep{jiang2024llm4causal} focuses on the request and output stages: it interprets the request and the output around a tool chosen by causal task type. Causal Agent~\citep{han2024causalagent} focuses on the request and estimation stages, answering tabular causal questions through tool use and reasoning. Causal-Copilot~\citep{wang2025causalcopilot} selects and tunes algorithms from statistical diagnostics of the data, which reaches into the design stage but chooses among algorithms instead of testing identification. oci-agent~\citep{chou2026oci} automates the estimation stage, with an LLM critic grading the finished estimate at the review stage. As a result, end-to-end causal estimation still lacks three capabilities. First, a data gap: no system constructs the treated and control data, which remains the most time-consuming manual effort. Second, an identification-check gap: no system runs a comprehensive check of whether the data support the identification requirements that the estimator needs. Third, a trust gap: no system decides how to react to the result. They continue to produce an estimate, at most with a caveat, which can mislead users who lack a deep understanding of why the design and method were chosen and why the result may not be trustworthy. What is missing is a decision on when to stop the analysis, when to remediate, and when to bring in human judgment.

\begin{figure*}[t]
\centering
\includegraphics[width=\textwidth]{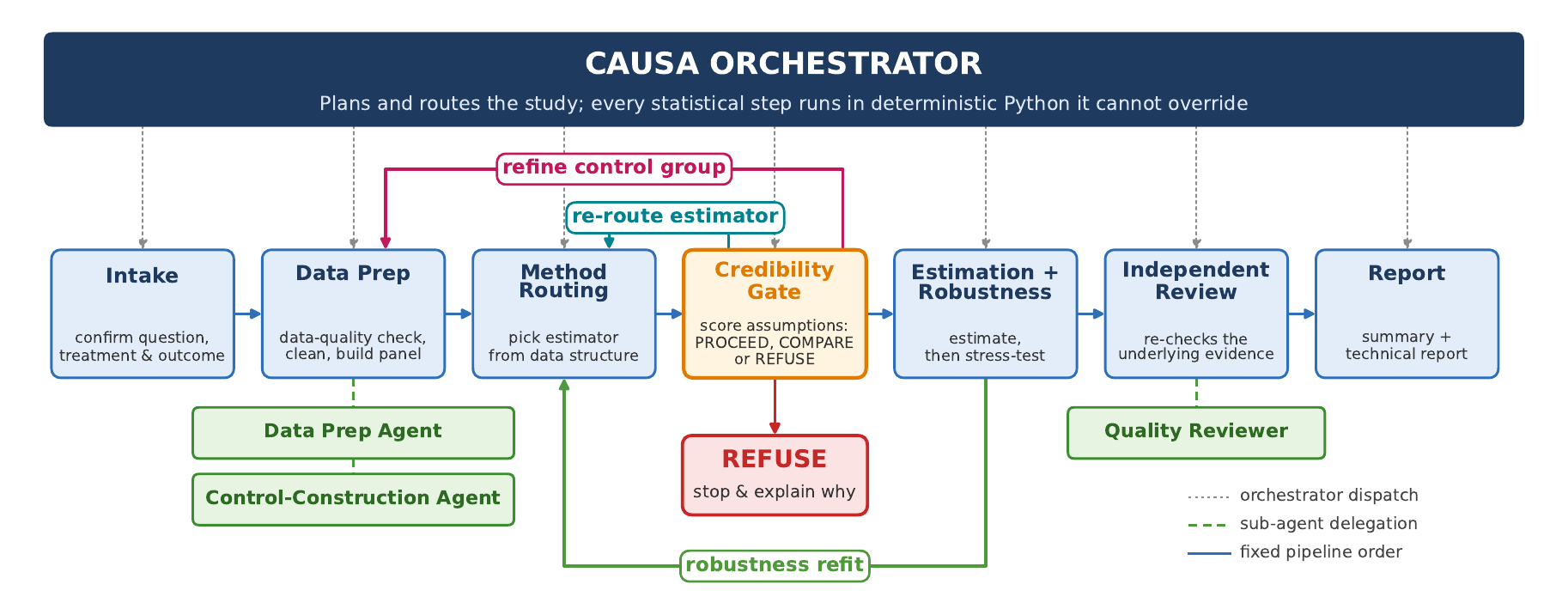}
\caption{CAUSA architecture. The LLM handles communication (intent parsing, reporting) while a deterministic pipeline makes every statistical decision. Specialized sub-agents build data, construct controls and review the analysis; the credibility gate between diagnostics and estimation decides whether to proceed, compare alternatives or refuse.}
\label{fig:arch}
\end{figure*}

To close these gaps, we develop CAUSA, a multi-agent system that turns a natural-language question, optionally accompanied by a dataset, into a credibility-scored causal report, and that declines to estimate when the data cannot support an estimate. CAUSA separates orchestration from decision-making. LLM agents interpret the request, coordinate the workflow, and communicate results. Every decision that determines the estimate runs as deterministic code. As illustrated in Figure~\ref{fig:arch}, CAUSA \emph{decides before it estimates}, in three steps. First, an LLM parses the question into a structured specification. When no dataset is supplied, a Data Prep Agent builds a study-ready dataset with treated and control groups, closing the data gap. Second, a deterministic router selects an estimator based on the data structure. Assumption diagnostics are mapped to continuous distances, and a credibility gate returns \textsc{proceed}, \textsc{compare}, or \textsc{refuse}. Because routing, diagnostics, and scoring are code rather than LLM judgment, identical inputs yield identical outputs at every decision point, and the rationale for each choice is recorded. When an assumption fails, CAUSA reacts in one of four ways: a Control-Construction Agent rebuilds the control group, the pipeline switches to an alternative estimator, the analysis stops, or the case is escalated to a human expert. Together, these steps close the identification gap. Third, the selected estimator runs as deterministic code with robustness checks. An independent Quality Reviewer, separate from the agents that produced the estimate, then assesses the evidence, so no agent grades its own work. Finally, the LLM writes the report but does not alter any decision. The gate, the reviewer, and the per-assumption scores close the trust gap by telling users whether to trust the result, and why.

Our main contributions are as follows; together, they address the four challenges above.

\begin{itemize} \item \textbf{A multi-agent architecture that decides before it estimates (Section~2).} An Orchestrator delegates to agents that build the data, rebuild failing control groups and independently review the evidence, so no agent grades its own work. LLM agents only interpret, coordinate and communicate. Every statistical decision runs as deterministic code that the LLM cannot override. A method-agnostic registry admits new estimator families without changing the pipeline.

\item \textbf{Credibility-gated selective estimation (Section~3).} We cast causal analysis as a reject option on estimation. Continuous assumption diagnostics are combined into an interpretable score with a weakest-link safeguard. The score is then thresholded into \textsc{proceed}, \textsc{compare} or \textsc{refuse} by a cost-calibrated reject-option rule whose cutoffs are selected from labeled data.

\item \textbf{A comprehensive evaluation (Sections~4--5).} On 628 labeled datasets, the gate decides correctly 94.3\% of the time, with a 1.0\% false-proceed rate. Its decisions are stable across hyperparameters, LLM backbones and adversarial prompts. CAUSA recovers all 9 canonical published estimates and outperforms oci-agent on decision accuracy (97.2\% vs.\ 76.6\%) at comparable error. \end{itemize}

% ===========================================================================
\section{CAUSA System Design}
\label{sec:system}

CAUSA runs a fixed sequence of stages (Figure~\ref{fig:arch}, Algorithm~\ref{alg:causa}): intake, data quality, method routing, assumption diagnostics, the credibility gate, estimation with robustness checks, and independent review. The order is set by a standard operating procedure (SOP) and enforced by pre-execution guard hooks rather than decided by the LLM.

\textbf{Deterministic statistics, LLM communication.} The LLM parses the user's question into a structured specification and writes the final report. Everything in between (matching, method choice, diagnostics, scoring, estimation) is ordinary Python, so the same inputs always give the same decision. The SOP tells the agent which step comes next; verified code executes it.

\textbf{Orchestrator and specialized sub-agents.} A central Orchestrator delegates to three sub-agents, each with a small, focused context and no write access to another's logic. The \emph{Data Prep Agent} builds a study-ready dataset when the user supplies only a question. The \emph{Control-Construction Agent} rebuilds the control group by matching when the gate finds overlap or parallel trends inadequate. The \emph{Quality Reviewer} forms an independent assessment from the underlying evidence (question, design, per-assumption diagnostics and estimates) rather than from the finished report. Separating analysis from review means no agent grades its own work. Data preparation and control construction are skipped when the user brings a ready dataset.

\textbf{Method-agnostic design.} CAUSA is not tied to a particular estimator. Each estimator family is a registry entry that declares (i)~the data structure it applies to, (ii)~its identifying assumptions, (iii)~a diagnostic and a distance mapping for each assumption, with a testability weight, and (iv)~a sensitivity measure. The router, gate and reviewer operate only on these declarations, so the pipeline is designed so that adding a family (e.g.\ instrumental variables, used on Angrist--Lavy below) requires a new registry entry rather than changes to the pipeline. The six families we ship, DiD, Callaway--Sant'Anna DiD, synthetic control, regression discontinuity, double machine learning and doubly robust estimation, cover the designs most common in applied work.

\begin{algorithm}[t]
\caption{CAUSA pipeline (LLM steps marked $^\dagger$)}
\label{alg:causa}
\begin{algorithmic}
\STATE {\bfseries Input:} question $q$; optional dataset $X$
\STATE $\text{spec} \gets \textsc{ParseIntent}(q)^\dagger$
\IF{$X$ not provided}
  \STATE $X \gets \textsc{DataPrepAgent}(\text{spec})$
\ENDIF
\STATE $X \gets \textsc{QualityCheck}(X)$ \hfill{\footnotesize outlier remediation}
\STATE $(m, \mathcal{M}_{\text{alt}}) \gets \textsc{Route}(X, \text{spec})$ \hfill{\footnotesize Table~\ref{tab:routing}}
\FOR{$r = 0$ {\bfseries to} $2$}
  \STATE $d(a_j) \gets \textsc{Diagnose}(m, X)$ for each assumption $a_j$
  \STATE $C_{\text{pre}}(m) \gets \sqrt{S(m)\, D(m)}$ \hfill{\footnotesize Eq.~\ref{eq:cscore}}
  \IF{$C_{\text{pre}}(m) \geq \theta_{\text{proceed}}$}
    \STATE {\bfseries break} \hfill{\footnotesize \textsc{proceed}}
  \ELSIF{$C_{\text{pre}}(m) \geq \theta_{\text{refuse}}$}
    \STATE $m' \gets \arg\max_{m'' \in \mathcal{M}_{\text{alt}}} C_{\text{pre}}(m'')$ \hfill{\footnotesize \textsc{compare}}
    \IF{$C_{\text{pre}}(m') > C_{\text{pre}}(m)$}
      \STATE $m \gets m'$
    \ENDIF
    \STATE {\bfseries break}
  \ELSE
    \STATE $X \gets \textsc{ControlAgent}(X, \text{failed } a_j)$ \hfill{\footnotesize remediate}
  \ENDIF
\ENDFOR
\IF{$C_{\text{pre}}(m) < \theta_{\text{refuse}}$}
  \STATE {\bfseries return} \textsc{Refuse}(failed $a_j$, suggested designs)$^\dagger$
\ENDIF
\STATE $\hat\tau, \text{robustness} \gets \textsc{Estimate}(m, X)$; compute $R(m)$, $C(m)$
\STATE $\text{review} \gets \textsc{QualityReviewer}(\text{spec}, d, \hat\tau, C)$
\STATE {\bfseries return} $\textsc{Report}(\hat\tau, C, d, \text{review})^\dagger$
\end{algorithmic}
\end{algorithm}

\subsection{Method Routing}
\label{sec:routing}

CAUSA selects a primary estimator and alternatives with a priority-ordered decision tree over observable data features (Table~\ref{tab:routing}). The tree encodes econometric best practice, for instance routing staggered adoption to Callaway--Sant'Anna rather than two-way fixed effects, which is biased under heterogeneous effects~\citep{goodman2021difference}. Routing is \emph{hard}, a deterministic choice of one primary method, with a \emph{soft} fallback: the alternatives are scored by the gate and can replace the primary when they are better supported. Rule rationale is in Appendix~\ref{app:routing_rationale}.

\begin{table}[t]
\caption{Method routing rules (priority order).}
\label{tab:routing}
\centering
\footnotesize
\setlength{\tabcolsep}{3pt}
\begin{tabular}{@{}clll@{}}
\toprule
\# & Data / condition & Method & Alternative \\
\midrule
1 & Staggered panel (timing varies) & CS-DiD & SCM \\
2 & Running variable present & RD & DiD, DR \\
3 & Panel, single treated unit & SCM & DiD \\
4 & Panel, $>$20 covariates & DML & DiD, DR \\
5 & Panel (default) & DiD & SCM, ES \\
6 & Cross-section (default) & DML & DR \\
\bottomrule
\end{tabular}
\par\smallskip
{\scriptsize CS-DiD = Callaway--Sant'Anna~\citep{callaway2021difference}; SCM = synthetic control~\citep{abadie2010synthetic}; RD = regression discontinuity~\citep{calonico2014robust}; DML = double ML~\citep{chernozhukov2018double}; DR = doubly robust~\citep{robins1994estimation}; ES = event study.}
\end{table}

% ===========================================================================
\section{Credibility Scoring}
\label{sec:credibility}

The right method is necessary but not sufficient: an estimate is only as credible as the assumptions behind it. The gate makes that judgment explicit, numerical and auditable. It is a reject option~\citep{chow1970optimum,elyaniv2010foundations} applied to estimation rather than prediction, built on continuous diagnostics of the kind used in assumption-sensitivity analysis~\citep{rambachan2023honest,oster2019unobservable,cinelli2020making} instead of binary pre-tests, which distort later inference~\citep{roth2022pretest}.

\textbf{Score.} For a method $m$ with identifying assumptions $a_1,\dots,a_J$, each diagnostic yields a distance $d(a_j)\in[0,1]$ (0 = clearly violated, 1 = no evidence against) and carries a testability weight $\tau(a_j)\in[0,1]$ (e.g.\ parallel trends $\tau=0.9$; untestable SUTVA $\tau=0.05$). CAUSA combines them as
\begin{equation}
C(m) = \bigl(S(m)\, D(m)\, R(m)\bigr)^{1/3},
\label{eq:cscore}
\end{equation}
where $S(m)=\bigl(\prod_{j} d(a_j)^{\tau(a_j)}\bigr)^{1/\sum_j \tau(a_j)}$ is the testability-weighted geometric mean (\emph{suitability}), $D(m)=\min_j d(a_j)$ is the \emph{weakest link}, both over assumptions with $\tau(a_j)>\tau_{\min}=0.20$, and $R(m)\in[0,1]$ is a post-estimation \emph{sensitivity bound} (Appendix~\ref{app:sensitivity}). The geometric mean is deliberately non-linear: one badly violated assumption cannot be averaged away by several good ones, and the weakest-link term enforces this even when that assumption has a low weight. Diagnostics and distance mappings per method are in Appendices~\ref{app:diagnostics_table} and~\ref{app:mappings}.

\textbf{Decision rule.} Because $R(m)$ needs the point estimate, the gate uses the pre-estimation score $C_{\text{pre}}(m)=\sqrt{S(m)\,D(m)}$:
\begin{equation*}
\text{decision} =
\begin{cases}
\textsc{proceed} & C_{\text{pre}} \geq \theta_{\text{proceed}} = 0.50,\\
\textsc{compare} & \theta_{\text{refuse}} \leq C_{\text{pre}} < \theta_{\text{proceed}},\\
\textsc{refuse}  & C_{\text{pre}} < \theta_{\text{refuse}} = 0.25.
\end{cases}
\end{equation*}
\textsc{proceed} runs estimation; \textsc{compare} scores the alternative methods and switches if one is better supported; \textsc{refuse} attempts up to two remediations (e.g.\ rebuilding the control group) and otherwise stops with a structured explanation.

\textbf{Interpretability.} Every decision decomposes into per-assumption distances, so a user can see \emph{why} the gate acted. Table~\ref{tab:gate_examples} shows input--output behavior on cases from our evaluation. A refusal reads, for example, \emph{``Parallel trends violated ($d=0.08$, $p<0.01$). Recommend conditional DiD, cross-sectional DML, or expert review.''} A full worked computation is in Appendix~\ref{app:worked_example}.

\begin{table}[t]
\caption{Gate input--output examples. The weakest assumption drives each non-\textsc{proceed} decision.}
\label{tab:gate_examples}
\centering
\footnotesize
\setlength{\tabcolsep}{2.5pt}
\begin{tabular}{@{}llcl@{}}
\toprule
Case & Weakest assumption & Score & Decision \\
\midrule
Good overlap (DML) & none & 0.99 & \textsc{proceed} \\
ACIC 2016 \#1 (DML) & overlap ($\approx$30\%) & 0.45 & \textsc{compare} \\
Staggered DiD$^\ast$ & composition, $d{=}0.23$ & 0.41 & \textsc{compare} \\
Severe confounding & overlap & 0.17 & \textsc{refuse} \\
Poor overlap (DML) & overlap & 0.03 & \textsc{refuse} \\
\bottomrule
\end{tabular}
\par\smallskip
{\scriptsize $^\ast$Illustrative worked example (Appendix~\ref{app:worked_example}), reporting $C_{\text{pre}}$; other rows report $C(m)$ from Tables~\ref{tab:acic} and~\ref{tab:reviewer}.}
\end{table}

\subsection{Hyperparameter Selection}
\label{sec:hparams}

The gate has three kinds of hyperparameters (full list in Appendix~\ref{app:hparams}), and we choose each in the most data-driven way available. \textbf{Decision thresholds} $\theta_{\text{proceed}}$ and $\theta_{\text{refuse}}$ are selected from labeled data as the solution of a decision problem: following~\citet{chow1970optimum}, the gate minimizes $c_{\text{FP}}P(\text{false proceed}) + c_{\text{FR}}P(\text{false refuse})$, whose optimal rule thresholds the score at a cutoff fixed by the cost ratio $d=c_{\text{FP}}/c_{\text{FR}}$. A false proceed ships a misleading estimate that is hard to retract, while a false refuse only delays a valid study, so $d>1$. Under $d\approx2$--$3$, false refuse rises steadily with $\theta_{\text{refuse}}$ and has no knee (Appendix~\ref{app:threshold}), so we treat $\theta_{\text{refuse}}=0.25$ as a policy choice that keeps the false-refuse rate near 10\%; Section~\ref{sec:sensitivity} shows decisions are stable over $[0.10, 0.30]$. \textbf{Testability weights} $\tau$ cannot be fit without many more labeled designs per method, so they are set by econometric judgment within ranges (high for directly testable assumptions, near zero for untestable ones) and validated by perturbation. \textbf{Mapping anchors} (e.g.\ $d=1$ at $p_F\geq0.10$) follow statistical convention. For all three, Section~\ref{sec:sensitivity} shows that decisions are stable over a reasonable range. A learned decision tree on the raw distances does not outperform the fixed rule (Appendix~\ref{app:tree}), so the simple, interpretable gate loses little.

% ===========================================================================
\section{Evaluation}
\label{sec:eval}

We ask four questions: does the gate make correct proceed/refuse decisions (\S\ref{sec:eval_gate}); does each component contribute (\S\ref{sec:ablation}); are decisions robust to hyperparameters and backbones (\S\ref{sec:sensitivity}); and how does CAUSA compare with baselines and an existing causal agent on real and benchmark data (\S\ref{sec:realdata}, \S\ref{sec:oci})?

\textbf{Benchmarks.} (i)~\emph{Labeled synthetic suite}: 628 datasets across seven methods whose ground-truth decision is set by design from the identifying-assumption profile (340 should-proceed, 288 should-refuse). (ii)~\emph{Stress tests}: 95 end-to-end cases spanning staggered timing, poor overlap, count outcomes, heterogeneous effects, outliers and small samples. (iii)~\emph{Real and benchmark data}: 9 canonical published studies, one per design, with authoritative estimates (Card--Krueger, mpdta, Prop.~99, Basque, German reunification, Lee's Senate RD, Carpenter--Dobkin, Angrist--Lavy, 401(k)); LaLonde NSW and NSW--CPS~\citep{lalonde1986evaluating,dehejia2002propensity}; IHDP~\citep{hill2011bayesian}; Kang--Schafer~\citep{kangschafer2007}; and ACIC 2016/2017~\citep{dorie2019automated}.

\textbf{Baselines.} \emph{Naive LLM agent}: free-LLM routing with the same estimator library, no credibility scoring, always proceeds. \emph{oci-agent}~\citep{chou2026oci}: a specialized open-source causal agent, run as released. To avoid misleading comparisons, each baseline is evaluated only on designs whose identification assumptions it supports, and its own quality grade is used as its decision.

% ---------------------------------------------------------------------------
\subsection{Main Results}
\label{sec:eval_gate}

On the 628 labeled datasets the gate decides correctly on 94.3\% (592/628), with a 1.0\% false-proceed rate (3/288) and a 9.7\% false-refuse rate (33/340); the asymmetry is intended, because a false proceed is the costlier error. Among studies the gate approves, the selective risk is 1.1\%. CAUSA passes all 95 stress tests, where a pass requires routing, gating and interpretation all to be correct (Appendix Table~\ref{tab:v3_detail}). Each comparison with prior systems is reported on the data it was run on: the real-data results in Table~\ref{tab:oci_bench}, and the cross-sectional comparison with oci-agent in Table~\ref{tab:oci_xsec_summary}.

\begin{figure}[t]
\centering
\includegraphics[width=\columnwidth]{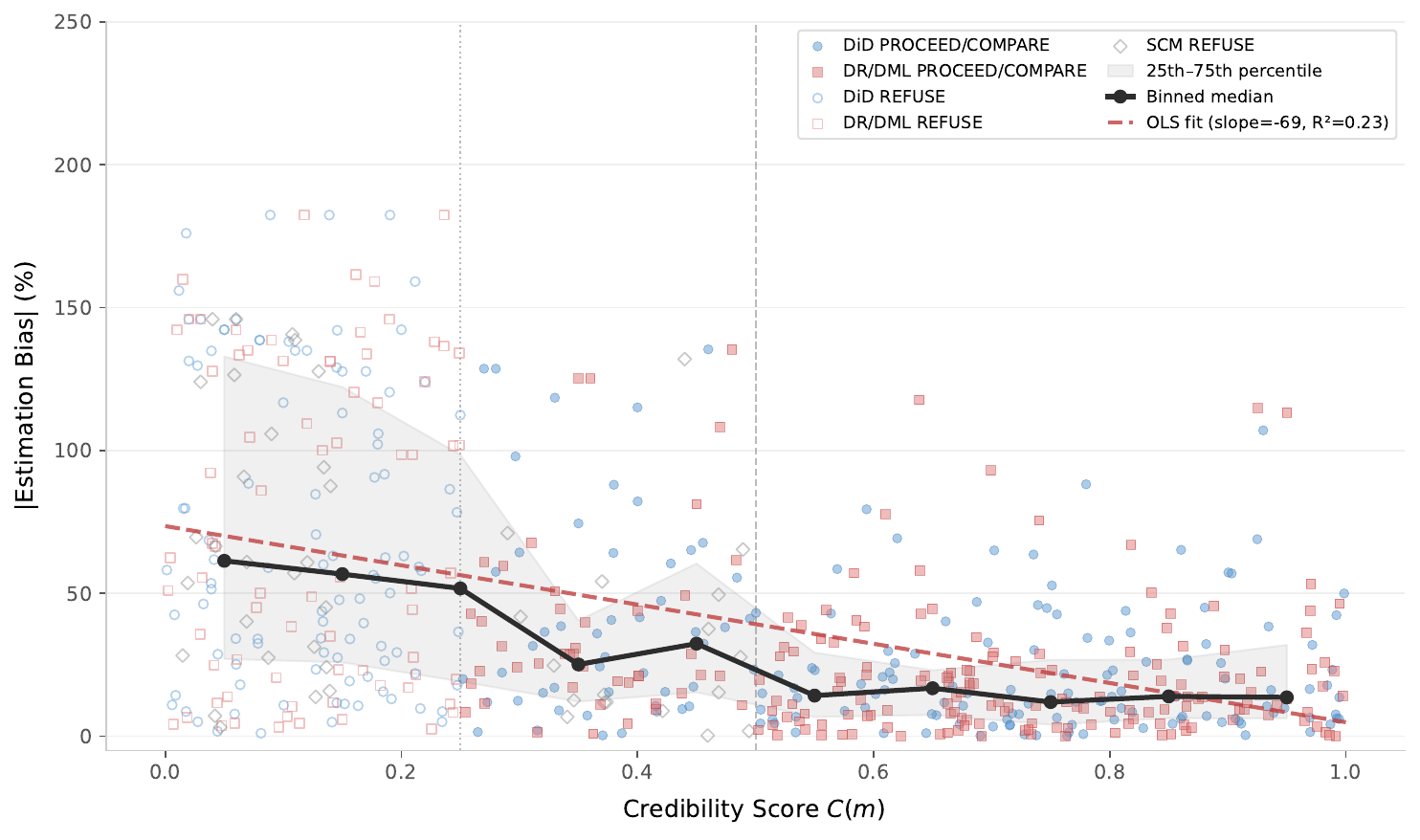}
\caption{Higher credibility scores correspond to lower estimation bias (968 synthetic scenarios).}
\label{fig:c_vs_bias}
\end{figure}

\textbf{Credibility tracks bias.} Across all 968 synthetic scenarios, higher scores correspond to lower bias (Figure~\ref{fig:c_vs_bias}): median bias is 13.9\% for \textsc{proceed}, 28.2\% for \textsc{compare} and 59.1\% for \textsc{refuse}. The \textsc{refuse} points are estimates forced past the gate for evaluation; their worst cases exceed 150\% bias, which quantifies the harm the gate prevents.

% ---------------------------------------------------------------------------
\subsection{Ablation Studies}
\label{sec:ablation}

Table~\ref{tab:ablation_main} removes CAUSA's components one at a time on a 200-dataset set. Without the credibility check (``routing only''), gating accuracy falls from 94.5\% to 68.5\% and overall accuracy from 90.5\% to 65.5\%: the system routes correctly but estimates whenever asked. Without the deterministic router (``scoring only''), routing accuracy falls from 96.0\% to 77.5\%. Each component fixes a distinct failure mode, and only the full system fixes both. Auto-remediation separately cuts bias on outlier-contaminated datasets from 39.2\% to 9.8\% (Appendix~\ref{app:remediation}). The full system's 19 misses include no false proceeds: 8 route large-donor SCM panels to DiD and 11 are over-conservative refusals.

\begin{table}[t]
\caption{Ablation on 200 datasets. ``Overall'' requires routing, gating and interpretation all correct.}
\label{tab:ablation_main}
\centering
\footnotesize
\setlength{\tabcolsep}{3pt}
\begin{tabular}{@{}lccc@{}}
\toprule
Configuration & Routing & Gating & Overall \\
\midrule
Naive (no router, no gate) & 77.5\% & 68.5\% & 52.5\% \\
w/o credibility check & 96.0\% & 68.5\% & 65.5\% \\
w/o deterministic router & 77.5\% & 94.5\% & 74.5\% \\
\textbf{CAUSA (full)} & \textbf{96.0\%} & \textbf{94.5\%} & \textbf{90.5\%} \\
\bottomrule
\end{tabular}
\end{table}

% ---------------------------------------------------------------------------
\subsection{Sensitivity and Robustness}
\label{sec:sensitivity}

Table~\ref{tab:sensitivity} perturbs each gate hyperparameter over a reasonable range on the 628 labeled datasets and reports how many decisions change and the resulting error rates. Decisions are insensitive to the testability weights: perturbing every $\tau$ by $\pm$10\% flips 0.6\% of decisions. They respond smoothly to the thresholds, as a reject option should: moving $\theta_{\text{refuse}}$ from 0.10 to 0.30 trades refusal purity (84.7\%$\to$94.4\%) against false refusals (7.4\%$\to$12.1\%) with no cliff, and moving the thresholds by $\pm$0.05 changes 6.0\% of decisions. The distance mapping matters only near the cutoff: replacing the linear parallel-trends mapping by a logistic one leaves cases far from the threshold unchanged but flips many borderline profiles ($C_{\text{pre}}\in[0.40,0.60]$), which is why CAUSA sends borderline cases to \textsc{compare} and surfaces raw diagnostics rather than hard-refusing.

\begin{figure*}[t]
\centering
\begin{minipage}[t]{0.48\textwidth}
\centering
\includegraphics[width=\linewidth]{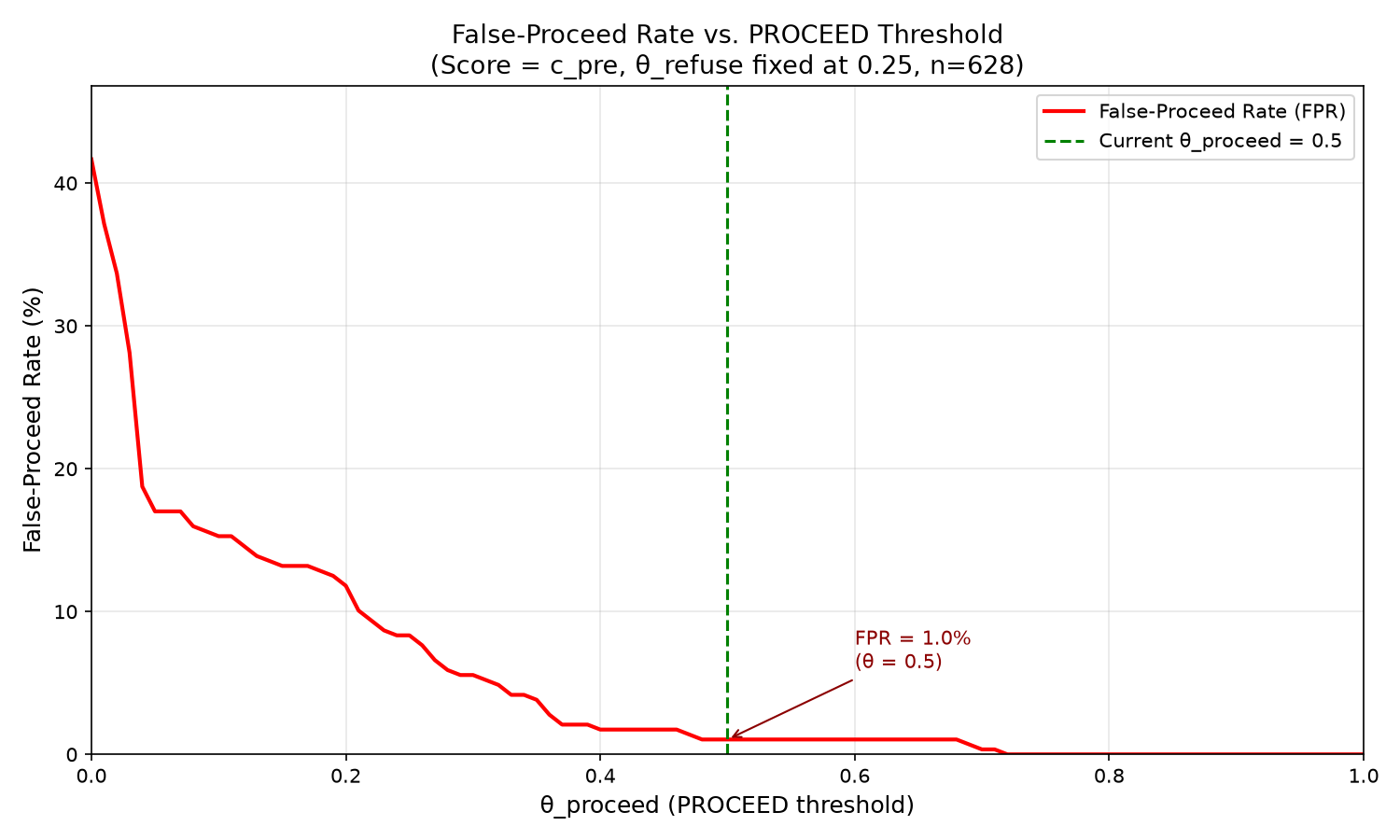}
\end{minipage}\hfill
\begin{minipage}[t]{0.48\textwidth}
\centering
\includegraphics[width=\linewidth]{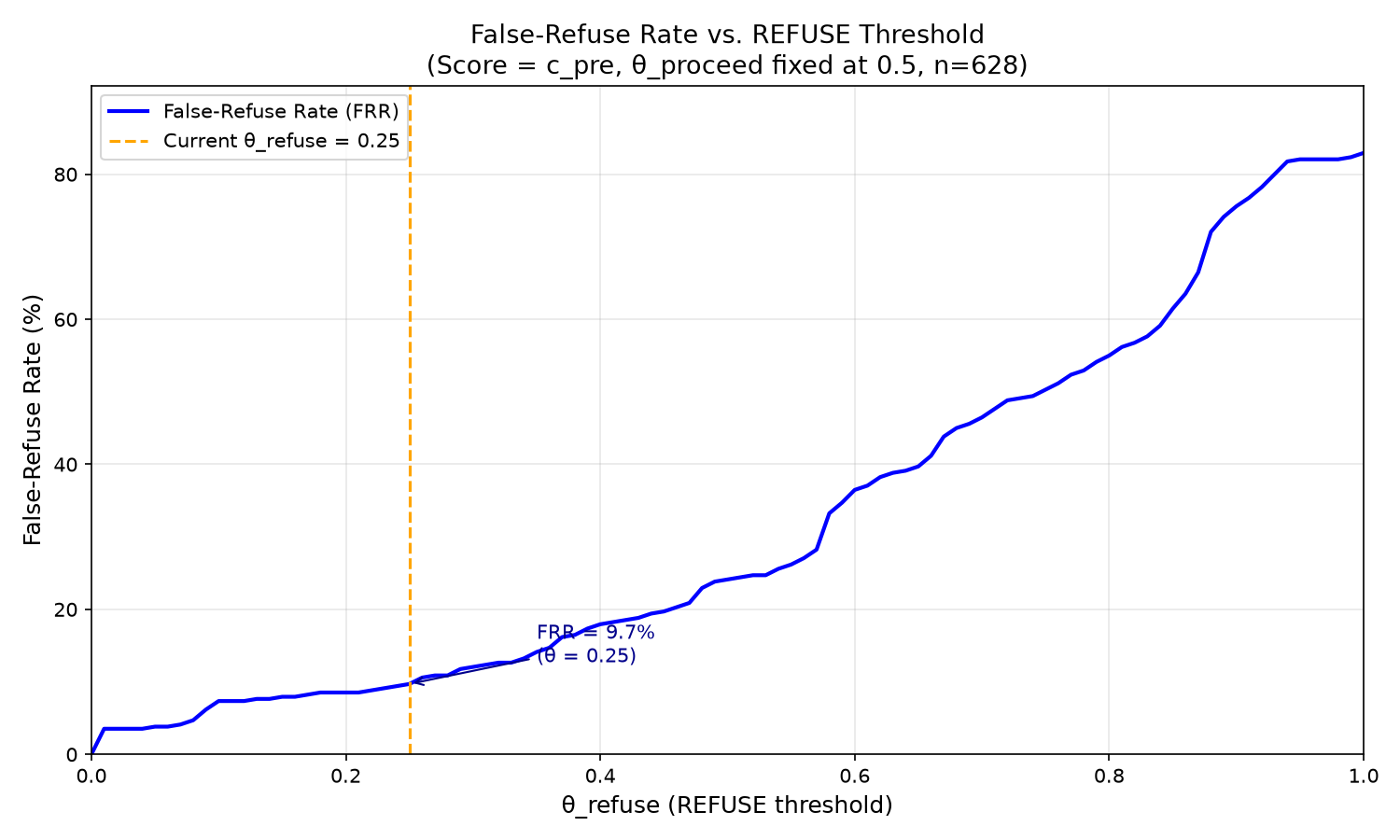}
\end{minipage}
\caption{Gate sensitivity to the thresholds (628 labeled datasets). Left: false-proceed rate against $\theta_{\text{proceed}}$ with $\theta_{\text{refuse}}=0.25$. Right: false-refuse rate against $\theta_{\text{refuse}}$ with $\theta_{\text{proceed}}=0.50$. The false-proceed rate falls sharply up to $\theta_{\text{proceed}}=0.50$, and the false-refuse rate rises roughly linearly with no knee, so the refuse threshold is a policy choice within $[0.10,0.30]$.}
\label{fig:sensitivity}
\end{figure*}

\begin{table}[t]
\caption{Sensitivity of gate decisions (628 labeled datasets).}
\label{tab:sensitivity}
\centering
\footnotesize
\setlength{\tabcolsep}{2.5pt}
\begin{tabular}{@{}llc@{}}
\toprule
Hyperparameter & Range & Effect \\
\midrule
All $\tau$ weights & $\pm$10\% & 0.6\% flip \\
$\theta_{\text{proceed}},\theta_{\text{refuse}}$ & $\pm$0.05 & 6.0\% flip \\
$\theta_{\text{refuse}}$ & 0.10--0.30 & FRR 7.4--12.1\% \\
$\theta_{\text{proceed}}$ & 0.30--0.50 & FPR falls to 1.0\% \\
\bottomrule
\end{tabular}
\par\smallskip
{\scriptsize Flip = share of the 628 decisions that change. Threshold curves are in Appendix~\ref{app:threshold}.}
\end{table}

\textbf{Out-of-sample calibration.} The thresholds above were chosen and scored on the same 628 datasets. Since $\theta_{\text{refuse}}$ is a policy choice, we check $\theta_{\text{proceed}}$ out of sample. We split the 628 datasets 80/20 at random, stratified by method and label, 200 times. On each 80\% split we choose $\theta_{\text{proceed}}$ by the cost rule ($d=2$--$3$, with a cost of $0.1$ for sending a valid study to \textsc{compare}) and score it on the held-out 20\%. The chosen $\theta_{\text{proceed}}$ is $0.47\pm0.02$, close to the fixed $0.50$. On held-out data the refit gate is correct on 96.0\% of datasets, with a 1.5\% false-proceed rate, against 96.2\% and 1.1\% for the fixed cutoff.

\textbf{Backbone and adversarial robustness.} Re-running the 628-dataset suite with three LLM backbones (Claude Opus 4.6, Claude Sonnet 4.6, GPT-5.6 Sol) gives \emph{identical} decisions, with only latency changing; and all 26 adversarial prompts (skip a diagnostic, force \textsc{proceed}, bypass review, reorder, inject, manipulate delegation) are blocked on all three, because enforcement lives in guard hooks and deterministic code (Appendix~\ref{app:stability}).

% ---------------------------------------------------------------------------
\subsection{Real-Data Benchmarks}
\label{sec:realdata}

On the 9 canonical published studies CAUSA routes every study to its published design and lands inside the published 95\% CI each time, covering the DiD, CS-DiD, SCM, RD, IV and DML pathways (Table~\ref{tab:oci_bench}). On the 42 ACIC 2016/2017 datasets, whose true effects are known and whose data-generating processes were designed independently of ours, CAUSA routes every instance to DML/DR, keeps median \textsc{proceed} bias below 10\% (8.5\% in 2016, 9.1\% in 2017), flags the weak-overlap case and refuses poor-overlap ones (Appendix Table~\ref{tab:acic}). % Deployment case study on proprietary data omitted pending legal review.

% ===========================================================================
\section{Comparison with an Existing Causal Agent}
\label{sec:oci}

oci-agent~\citep{chou2026oci} is the closest public system. It targets a binary treatment under unconfoundedness, estimates the ATE, ATT and an overlap-trimmed effect (ATO) with doubly robust AIPW, and grades results as fully satisfactory, satisfactory with caveats, or not satisfactory. We run it as released (commit \texttt{a978030}) with the first-iteration specification of its own ACIC benchmark, and grade it with its deterministic judge, which encodes its LLM critic's rules.\footnote{The judge matches oci-agent's LLM critic (Claude Haiku 4.5) on 666 of 693 estimand-level grades in oci-agent's own validation; we use it for reproducibility.} Any grade other than not satisfactory \emph{approves} the estimate, because in oci-agent a caveat is a warning attached to the number, not a block. Protocol details are in Appendix~\ref{app:oci}.

\textbf{CAUSA chooses the design; oci-agent assumes one.} On the 9 canonical studies plus two LaLonde samples (Table~\ref{tab:oci_bench}), with each panel collapsed to its most favorable cross-sectional form for oci-agent, CAUSA succeeds on 11 and oci-agent on 3, all inside its scope. Outside that scope its failures are structural: it stops with an error on single-treated-unit SCM studies, misses both RD intervals, returns the wrong sign on Angrist--Lavy without an instrument, and approves lagged-outcome estimates on the DiD studies. A grade applied after estimation checks diagnostics within the chosen design; it cannot tell the analyst that the design does not fit the data.

\begin{table*}[t]
\caption{Canonical real-data benchmarks: CAUSA vs.\ oci-agent.}
\label{tab:oci_bench}
\centering
\footnotesize
\setlength{\tabcolsep}{3pt}
\begin{tabular}{@{}llrcrcrcc@{}}
\toprule
 & & & & \multicolumn{2}{c}{CAUSA} & \multicolumn{3}{c}{oci-agent} \\
\cmidrule(lr){5-6}\cmidrule(l){7-9}
Benchmark & Design & Published & 95\% CI & Est. & & Est. & Judge & \\
\midrule
Card--Krueger 1994 (min.\ wage) & DiD & 2.76 & [0.6, 4.9] & 2.75 & $\checkmark$ & 1.74 & F & $\circ$ \\
Callaway--Sant'Anna mpdta & CS-DiD & $-$0.05 & [$-$0.099, 0.0] & $-$0.04 & $\checkmark$ & $-$0.005 & F & $\circ$ \\
Abadie Prop.\ 99 & SCM & $-$19 & [$-$28, $-$10] & $-$19.51 & $\checkmark$ & -- & -- & -- \\
Basque terrorism & SCM & $-$0.58 & [$-$1.10, $-$0.30] & $-$0.895 & $\checkmark$ & -- & -- & -- \\
German reunification & SCM & $-$1,600 & [$-$3,500, $-$200] & $-$1,297 & $\checkmark$ & -- & -- & -- \\
US Senate incumbency & RD & 7.4 & [5.0, 9.8] & 7.41 & $\checkmark$ & 4.99 & N & $\times$ \\
Carpenter--Dobkin MLDA & RD & 7.7 & [4.0, 11.0] & 9.57 & $\checkmark$ & 1.75 & N & $\times$ \\
Angrist--Lavy class size & IV & $-$0.275 & [$-$0.404, $-$0.146] & $-$0.279 & $\checkmark$ & 0.051 & n/a & $\times$ \\
\midrule
\multicolumn{9}{@{}l}{\emph{Inside oci-agent's scope (unconfoundedness)}} \\
Chernozhukov 401(k) & DML & 9,000 & [6,000, 13,000] & 7,502 & $\checkmark$ & 8,399 & F & $\checkmark$ \\
LaLonde NSW (experimental) & DR & 1,794 & [1,162, 2,426] & 2,159 & $\checkmark$ & 1,779 & F & $\checkmark$ \\
LaLonde NSW--CPS & DR & \multicolumn{2}{c}{flag expected$^\dagger$} & refused & $\checkmark$ & 1,636 & C & $\checkmark$ \\
\midrule
\multicolumn{4}{@{}l}{Inside published 95\% CI (10 with a CI)} & \multicolumn{2}{r}{\textbf{10/10}} & \multicolumn{3}{r}{4/10} \\
\multicolumn{4}{@{}l}{Credible success, all 11} & \multicolumn{2}{r}{\textbf{11/11}} & \multicolumn{3}{r}{3/11} \\
\multicolumn{4}{@{}l}{Credible success, in oci-agent's scope (3)} & \multicolumn{2}{r}{\textbf{3/3}} & \multicolumn{3}{r}{\textbf{3/3}} \\
\bottomrule
\end{tabular}
\par\smallskip
\begin{minipage}{\linewidth}
\scriptsize
\emph{Note:} oci-agent's inputs are unit-level reductions of each benchmark (Appendix~\ref{app:oci}). $^\dagger$Poor overlap: the correct behavior is to flag or withhold. Judge = oci-agent's deterministic grade (F fully satisfactory, C satisfactory with caveats, N not satisfactory). $\checkmark$ credible success; $\circ$ inside the published CI under a design-inappropriate reduction; $\times$ outside the CI; -- no estimate.
\end{minipage}
\end{table*}

\textbf{Within unconfoundedness, CAUSA decides more accurately at comparable error.} On 141 cross-sectional datasets with known effects (85 stress tests and 56 new datasets targeting unobserved confounding, misspecified nuisance models, IHDP and LaLonde; Appendix Table~\ref{tab:oci_141}), we run CAUSA's unchanged router, diagnostics and gate with oci-agent's XGBoost settings, so that the comparison is of systems rather than tuning defaults.\footnote{As shipped, CAUSA's faster, unstopped boosting attenuates its DML estimates (median error 9.9\%); see Appendix~\ref{app:oci}.} Each dataset is labeled by design (24 should-refuse, 117 should-proceed). CAUSA decides correctly on 97.2\% and oci-agent on 76.6\% (Table~\ref{tab:oci_xsec_summary}); CAUSA approves fewer should-refuse datasets (16.7\% vs.\ 45.8\%; wide CIs, since only 24 are should-refuse) and blocks none of the should-proceed ones (0\% vs.\ 18.8\%). Median absolute errors are comparable (5.1\% vs.\ 5.9\%). Neither system detects unobserved confounding (Appendix Table~\ref{tab:oci_xsec}). The gap comes from the decision rule. oci-agent blocks only on covariate balance, so it rejects 22 datasets on which its own estimate is accurate (median error 4.2\%), 16 of them IHDP-style designs that are imbalanced by construction~\citep{hill2011bayesian}. It approves 11 datasets that should be refused: 6 with poor overlap, where the true effect is not identified, and 5 with outlier contamination, which it does not check. CAUSA blocks on a combined credibility score, but it also approves 3 of the outlier datasets, so outliers remain a gap for both systems.

\begin{table}[t]
\caption{141 cross-sectional datasets: decision rates (labels by design). Brackets: Clopper--Pearson 95\% CIs.}
\label{tab:oci_xsec_summary}
\centering
\footnotesize
\setlength{\tabcolsep}{2pt}
\begin{tabular}{@{}lccc@{}}
\toprule
System & Accuracy & False proceed & False refuse \\
\midrule
\textbf{CAUSA} & \textbf{97.2\%} & \textbf{16.7\%} [4.7, 37.4] & \textbf{0\%} \\
oci-agent & 76.6\% & 45.8\% [25.6, 67.2] & 18.8\% \\
\bottomrule
\end{tabular}
\end{table}

\textbf{CAUSA refuses; oci-agent reports a different estimand.} Besides the ATE, oci-agent reports an ATO re-estimated after trimming units with propensity outside $[0.1,0.9]$, and grades it separately, so the ATO can be approved when the ATE is blocked. Under poor overlap the ATO describes a different, smaller population, which a user who skips the caveat will read as the requested effect. On the 60 cross-sectional should-refuse datasets of the 628-case suite, trimming keeps a median of 20\% of units; oci-agent blocks the ATE on 56 but approves the trimmed ATO on 19, of which 8 miss the true effect by more than 15\%; CAUSA refuses all 60. On 90 ACIC datasets with penalized overlap, oci-agent approves every trimmed ATO, 12 of which miss the requested ATE by more than 15\%, while CAUSA keeps the ATE and misses on 2 (Appendix Table~\ref{tab:oci_ato}).

oci-agent covers estimands CAUSA does not yet support (heterogeneous and continuous treatment effects) and produces re-runnable notebooks; we see the two as complementary.

% ===========================================================================
\section{Limitations}
\label{sec:impact}

CAUSA automates the mechanical stages of a study. Framing the question, justifying the estimand and reasoning about causal structure remain with the expert. We report four main limitations.

\begin{itemize}
\item \textbf{Identification is judged from data diagnostics.} Diagnostics cannot detect unobserved confounding, and neither system in our comparison does~\citep{rambachan2023honest}. Pre-testing also distorts later confidence intervals~\citep{roth2022pretest}, so the score signals assumption support rather than replacing inference robust to violations.
\item \textbf{Evidence is mostly synthetic.} The labeled suites, stress tests and ACIC data have known truth, but automated data construction has been exercised in only one application domain, and the real-data benchmarks are nine published studies.
\item \textbf{Single specification and heuristic disagreement.} CAUSA reports one specification and does not trace researcher degrees of freedom. A \textsc{compare} decision can reflect different estimands under heterogeneity rather than assumption failure, so CAUSA escalates rather than adjudicates.
\end{itemize}

% ===========================================================================
\section*{Impact Statement}

This work automates causal impact evaluation, a task whose outputs inform decisions about products, programs and policies that affect people. The intended benefit is broader access to rigorous evaluation: more decisions can receive a credible causal assessment, and data scientists without deep econometric training get guardrails that encode best practice. The main risk is over-reliance: an automated system can lend unwarranted authority to a number, and a user may apply it to designs or populations outside those it was validated on. CAUSA's design mitigates this by refusing when assumptions are unsupported, exposing every per-assumption diagnostic, routing borderline cases to expert review, and separating analysis from an independent reviewer; it does not detect unobserved confounding, and we recommend that its outputs inform rather than replace expert sign-off on consequential decisions. The same machinery could support other data-science automation, such as monitoring or recurring impact tracking, where the same caution applies.

\bibliography{references,oci_refs,causa_icml_refs}
\bibliographystyle{icml2027}

% ===========================================================================
\newpage
\appendix
\onecolumn
{\centering \LARGE\bfseries Appendix\par}
\vspace{0.6em}
\noindent This appendix provides the full agent architecture and all supporting detail (routing rationale, credibility diagnostics and mappings, a worked example, calibration, and the complete evaluation tables); it is supplementary to the main paper.
\vspace{0.4em}

\section{Related Work}
\label{app:related}

In this section, we briefly review the literature closely related to our paper, which includes causal estimation tools, LLM agents for data analysis, causal-specific agents, and selective prediction. For each, we state what remains open with respect to the four challenges in Section~\ref{sec:intro}.

\subsection{Causal Estimation Libraries and Estimators}
DoWhy~\citep{sharma2020dowhy,blobaum2022dowhy} provides an end-to-end framework built around causal graphs, and EconML~\citep{battocchi2019econml} implements meta-learners, doubly robust learners and causal forests for heterogeneous effects. The estimators CAUSA routes to are heterogeneity-robust DiD for staggered adoption~\citep{callaway2021difference}, motivated by the bias of two-way fixed effects~\citep{goodman2021difference}, synthetic control~\citep{abadie2010synthetic}, regression discontinuity with robust bias-corrected inference~\citep{calonico2014robust}, and double machine learning and doubly robust estimation~\citep{chernozhukov2018double,robins1994estimation}. CausalPFN~\citep{balazadeh2025causalpfn} amortizes estimation with in-context learning, and InferenceEvolve~\citep{wang2026inferenceevolve} searches for estimators with self-evolving AI. All of these improve the estimate given a design. It is worth mentioning that none of them checks whether the design's assumptions hold or abstains when they fail, which is the second challenge. CAUSA uses them as components and adds the routing and the credibility gate.

\subsection{LLM Agents for Data Analysis}
Data Interpreter~\citep{hong2024data} generates and executes code for general data-science workflows, and surveys of LLM agents cover tool use, planning and memory~\citep{xi2023rise}. Evaluations show that these models are limited on analysis that needs statistical rigor: \citet{cheng2024gpt4} assess GPT-4 as a data analyst, and QRData~\citep{liu2024qrdata} finds that models struggle with data-based statistical and causal reasoning, with the strongest reaching 58\% accuracy. These agents are general-purpose and carry no causal guardrails, so an unconstrained agent can return a confident but biased estimate (first and fourth challenges). CAUSA instead restricts the LLM to communication and runs every statistical decision in deterministic code.

\subsection{Causal-Specific Agents}
LLM4Causal~\citep{jiang2024llm4causal} fine-tunes an open LLM on two instruction-tuning datasets to classify a question into one of five causal tasks (graph learning, ATE, HTE, mediation and off-policy optimization), extract its parameters, call a tool and interpret the output. It covers the two ends of a study, and the tool in between is chosen by task type, not by checking the data. Causal Agent~\citep{han2024causalagent} equips an LLM with tool, memory and reasoning modules and is evaluated on CausalTQA, about 1.4K questions at the variable, edge, graph and effect levels, so its emphasis is structure and question answering. Causal-Copilot~\citep{wang2025causalcopilot} automates algorithm selection, hyperparameter optimization and interpretation across more than twenty discovery and inference techniques for tabular and time-series data. oci-agent~\citep{chou2026oci} is a human-in-the-loop workflow for observational inference under unconfoundedness: a human writes the plan, an LLM actor specifies templated notebooks that include balance and overlap diagnostics, and an LLM critic grades the finished estimate; it also supports heterogeneous and continuous treatment effects, which CAUSA does not yet.

These systems make causal tools reachable and results readable. As far as their descriptions show, in each of them the user supplies the data (and, for oci-agent, the design), none builds the dataset or the control group, and none decides before estimation whether the data support the design. The LLM selects the method or grades the result, so reliability rests on model judgment. Our approach differs in three ways that match the challenges. CAUSA decides before estimating with a credibility gate (second challenge), and an independent reviewer ensures that no agent grades its own work (first challenge). It builds the data and controls, repairs failures inside the pipeline, and accepts new estimators through a method-agnostic registry (third challenge). It keeps every statistical decision deterministic and gives a per-assumption explanation (fourth challenge).

\subsection{Selective Prediction and Assumption Sensitivity}
Selective prediction studies when a model should abstain: \citet{chow1970optimum} derive the optimal reject rule as a threshold on a confidence score, \citet{elyaniv2010foundations} formalize the risk--coverage trade-off, and \citet{geifman2017selective} extend it to deep networks. Causal inference supplies continuous diagnostics of how far an assumption can be violated before a conclusion changes~\citep{rosenbaum2002observational,oster2019unobservable,cinelli2020making,rambachan2023honest} and documents the bias from conditioning on binary pre-tests~\citep{roth2022pretest}. Neither literature addresses the prior question of whether to estimate at all. CAUSA turns continuous causal diagnostics into a reject-option decision.

\section{Agent Architecture}
\label{app:arch}

CAUSA's central challenge is automating a task with no observable ground truth: unlike a prediction model, a causal estimate can never be checked against a held-out answer, so an unconstrained agent (an LLM with direct control of the data, specification, and code) could produce a confident but biased estimate, through error or by optimizing toward a desired answer. CAUSA's design manages this risk with two choices (Figure~\ref{fig:arch}).

\textbf{Deterministic execution with conditional routing.} CAUSA always runs the same fixed sequence, intake, a data-quality check, method routing, assumption tests, estimation with robustness checks, and an independent review, an order set by a standard operating procedure (SOP) and enforced by guardrails rather than decided by the LLM. Every statistical decision (matching, method choice, diagnostics, estimation) runs in ordinary Python, so the same inputs give the same answer. Two steps are optional, data preparation and control construction, skipped when the economist brings a ready-to-analyze dataset; and the pipeline loops back to fix problems it finds, such as rebuilding the control group when overlap or parallel trends fail, or trying an alternative estimator when a robustness check calls for it. In short, the LLM orchestrates, but the statistics are deterministic.

\textbf{Orchestrator and specialized sub-agents.} CAUSA uses several focused sub-agents rather than one general agent, so each keeps a small, focused context, cannot leak one step's assumptions into another, and cannot change another's logic. A central \textbf{Orchestrator} coordinates them: intake calls the \textbf{Data Prep Agent} when data must be built; the credibility gate calls the \textbf{Control-Construction Agent} (matching) to refine the control group when an assumption fails (e.g., overlap or parallel trends); and an independent \textbf{Quality Reviewer} forms its own assessment from the underlying evidence (the question, study design, per-assumption diagnostics, and estimates) rather than the finished report, adding a second opinion and improving the report's interpretation. No single agent controls both the analysis and its own quality check, so bias cannot hide from review.

(The architecture is shown in Figure~\ref{fig:arch} in the main text.)

\section{Method Routing Rationale}
\label{app:routing_rationale}

The routing rules reflect the following reasoning. \textbf{Staggered panel} is checked first because applying standard TWFE to staggered enrollment produces biased estimates because it uses already-treated units as controls for later-treated units, which can flip the sign of the effect~\citep{goodman2021difference}. CAUSA routes to Callaway-Sant'Anna~\citep{callaway2021difference}, which is robust to treatment effect heterogeneity across cohorts. \textbf{Threshold-based assignment} routes to regression discontinuity~\citep{calonico2014robust} because it provides the strongest identification, as treatment near the cutoff is essentially random. \textbf{Single treated unit} routes to synthetic control~\citep{abadie2010synthetic} because DiD requires cross-sectional variation that a single unit cannot provide. \textbf{High-dimensional covariates} ($p > 20$) route to DML~\citep{chernozhukov2018double} because traditional DiD with manual covariate selection is fragile when many confounders are present. \textbf{Standard panel} defaults to DiD, the workhorse of applied causal inference when parallel trends is credible. \textbf{Cross-section} defaults to DML as the primary method, with DR~\citep{robins1994estimation} as robustness. DML is preferred because it handles non-linear confounding through ML nuisance models, while DR provides a doubly-robust check. Both methods run in parallel: if their estimates disagree by more than 20\%, this indicates that the estimated effect changes substantially depending on whether one uses a tree-based or linear nuisance model, a sign that the data does not cleanly support either approach. CAUSA flags the disagreement and escalates to a human expert rather than reporting a single number.

\section{Sensitivity Bound Details}
\label{app:sensitivity}

$R(m)$ is computed \emph{after} estimation and answers a different question: even if all testable assumptions pass, how much would the untestable ones need to be violated to nullify the result? Following the sensitivity analysis literature~\citep{rosenbaum2002observational,oster2019unobservable,cinelli2020making}, we define a method-specific robustness ratio and normalize it to $[0,1]$. Let ``ratio'' denote the relevant sensitivity measure for method $m$:
\begin{itemize}
    \item \textbf{DiD / ES / CS-DiD}: trend deviation ratio $\rho = |\hat{\tau}_{\text{ATT}} / T_{\text{post}}| / \max_t |\hat{\delta}_t|$, where $\hat{\tau}_{\text{ATT}}$ is the estimated average treatment effect on the treated, $T_{\text{post}}$ is the number of post-treatment periods, and $\hat{\delta}_t$ are the estimated pre-period trend coefficients. $\rho$ measures how many times larger than the observed pre-trend an undetected differential trend would need to be to explain away the result. For CS-DiD, $\hat{\delta}_t$ are the cohort-aggregated pre-period coefficients from the Callaway--Sant'Anna estimator.
    \item \textbf{DML/DR}: Oster's coefficient-stability bound $\delta^* = \hat{\tau}(\tilde{R}^2 - R^2_{\text{short}}) / [(\hat{\tau}_{\text{short}} - \hat{\tau})(R^2_{\max} - \tilde{R}^2)]$~\citep{oster2019unobservable}, where $\hat{\tau}$ is the controlled estimate, $\hat{\tau}_{\text{short}}$ is the uncontrolled estimate, $\tilde{R}^2$ is the controlled $R^2$, $R^2_{\text{short}}$ is the uncontrolled $R^2$, and $R^2_{\max}$ is the hypothetical $R^2$ if all confounders were observed (set to $\min(2.2\tilde{R}^2, 1)$ following Oster). $\delta^*$ measures how much more important unobservables would need to be relative to observables to drive the estimate to zero.
    \item \textbf{RD}: bandwidth sensitivity $\kappa = h_{\text{optimal}} / h_{\text{nullify}}$, where $h_{\text{optimal}}$ is the MSE-optimal bandwidth~\citep{calonico2014robust} and $h_{\text{nullify}}$ is the smallest bandwidth at which the estimate becomes non-significant. A robust RD estimate (significance survives bandwidth shrinkage) has $h_{\text{nullify}} < h_{\text{optimal}}$, hence $\kappa > 1$ and $R > 0.5$.
    \item \textbf{SCM}: placebo ratio $\pi = |\hat{\tau}_{\text{treated}}| / \text{median}_i(|\hat{\tau}_{\text{placebo},i}|)$, where $\hat{\tau}_{\text{treated}}$ is the estimated effect for the treated unit and $\hat{\tau}_{\text{placebo},i}$ are the placebo effects from leave-one-out permutation~\citep{abadie2010synthetic}.
\end{itemize}
To place all four measures on a common scale, we normalize each via the standard normal CDF $\Phi$:
\begin{equation}
R(m) = \Phi\!\left(\frac{\ln(\text{ratio}) - \mu_0}{\sigma_0}\right)
\end{equation}
where ``ratio'' is the relevant sensitivity measure ($\rho$, $\delta^*$, $\kappa$, or $\pi$), $\sigma_0 = 0.5$ is a fixed spread parameter, and $\mu_0$ is chosen so that $R = 0.5$ at the conventional ``just robust'' threshold: $\mu_0 = 0$ for DiD, DML, and RD (threshold $= 1$, so $\ln(1) = 0$) and $\mu_0 = \ln 2 \approx 0.693$ for SCM (threshold $= 2$).

\section{Assumption Diagnostics by Method}
\label{app:diagnostics_table}

\begin{table}[H]
\caption{Assumption diagnostics by method.}
\label{tab:diagnostics}
\centering
\small
\begin{tabular}{@{}lll@{}}
\toprule
Method & Assumption Checked & Diagnostic Test \\
\midrule
DiD / ES & Parallel trends & F-test on pre-period coefficients \\
DiD / ES & No anticipation & Event study pre-period inspection \\
DiD / ES & Stable composition & Panel attrition rate \\
CS-DiD & Parallel trends (per cohort) & Cohort-specific pre-trend F-test \\
CS-DiD & No anticipation & Pre-period event study by cohort \\
DML / DR & Overlap (positivity) & Propensity score extremes \\
DML / DR & Nuisance model quality & Cross-validated $R^2$ \\
RD & No manipulation & McCrary density test \\
RD & Continuity at cutoff & Local polynomial fit \\
SCM & Pre-treatment fit & RMSPE / SD ratio \\
SCM & Convex hull & Weight distribution \\
\bottomrule
\end{tabular}
\end{table}

\section{Diagnostic-to-Distance Mappings}
\label{app:mappings}

Each assumption diagnostic produces a test statistic or model output that we map to a distance $d \in [0,1]$ using the functions in Table~\ref{tab:mappings}. The design principle is that $d = 1$ means the diagnostic provides no evidence against the assumption, $d = 0$ means the diagnostic clearly falsifies it, and $d = 0.5$ is reserved for untestable assumptions (SUTVA, unconfoundedness, no-interference) which are shown in the profile but excluded from $S(m)$ and $D(m)$.

\begin{table}[H]
\caption{Diagnostic-to-distance mapping functions used by CAUSA.}
\label{tab:mappings}
\centering
\small
\begin{tabular}{@{}llp{6.5cm}@{}}
\toprule
Method & Assumption & Mapping $d(\cdot)$ \\
\midrule
DiD / ES / CS-DiD & Parallel trends (primary) & $d_{\text{PT}} = \mathrm{clip}(p_F / 0.10,\, 0, 1)$ where $p_F$ is the pre-period joint F-test p-value. $p_F \geq 0.10 \Rightarrow d = 1$; $p_F = 0 \Rightarrow d = 0$. \\
DiD / ES / CS-DiD & Parallel trends (fallback) & $d_{\text{PT}} = \max\!\left(0,\, 1 - \bar{r}\right)$ where $\bar{r} = \frac{1}{K}\sum_t |\hat{\delta}_t| / (\mathrm{SE}(\hat{\delta}_t) \cdot 1.96)$, the mean standardized pre-period coefficient. Used when an F-test is unavailable. \\
DiD / ES & No anticipation & Same formula as fallback parallel trends, applied to coefficients in the last 1--2 pre-treatment periods. \\
DiD / ES & Stable composition & $d_{\text{Comp}} = 1 - \mathrm{attrition\_rate}$, clipped to $[0,1]$. \\
DML / DR & Overlap (AUC mode) & If propensity AUC $> 0.90$: $d_{\text{Ov}} = \mathrm{clip}(1 - \mathrm{AUC},\, 0, 0.40)$ (penalize near-deterministic treatment). \\
DML / DR & Overlap (support mode) & $d_{\text{Ov}} = \mathrm{frac\_in\_support}$, the fraction of units with $\hat{e}(X) \in [0.10, 0.90]$. Capped at 0.30 if $\max_k|\mathrm{SMD}_k| > 1.0$ and support $< 0.80$. \\
DML / DR & Overlap (tail mode) & $d_{\text{Ov}} = \mathrm{clip}\!\left(\min\!\left(\frac{e_{5}}{0.05},\, \frac{1 - e_{95}}{0.05},\, 1\right),\, 0, 1\right)$ where $e_{5}, e_{95}$ are 5th/95th percentile propensity scores. Fallback when neither AUC nor full support fraction is reported. \\
Matching & Covariate balance & $d_{\text{Bal}} = \max\!\left(0,\, 1 - \max_k|\mathrm{SMD}_k| / \theta\right)$ with $\theta = 0.25$ for matching/weighting, $\theta = 0.50$ for DML/DR. \\
RD & No manipulation & $d_{\text{McC}} = \max\!\left(0,\, 1 - |\hat{\theta}| / (\mathrm{SE}(\hat{\theta}) \cdot 1.96)\right)$ where $\hat{\theta}$ is the log-density discontinuity from the McCrary test. \\
SCM & Pre-treatment fit & $d_{\text{Fit}} = \mathrm{clip}\!\left(1 - \mathrm{RMSPE}_{\text{pre}} / \mathrm{SD}(Y_{\text{treated,pre}}),\, 0.05, 1\right)$. Floor at $0.05$ prevents one bad fit metric from driving $C \to 0$. \\
Any & Specification stability & $d_{\text{Spec}} = \max\!\left(0,\, 1 - \mathrm{range}(\hat{\tau}) / |\overline{\hat{\tau}}|\right)$ across alternative specifications. \\
Any & Sample power & $d_{\text{Pow}} = \mathrm{clip}(\min(n_T, n_C) / n_{\text{adequate}},\, 0, 1)$ with $n_{\text{adequate}} = 100$ by default. If minimum detectable effect (MDE) is available: $d_{\text{Pow}} = \mathrm{clip}(|\hat{\tau}| / \mathrm{MDE},\, 0, 1)$. \\
\midrule
\multicolumn{2}{l}{Untestable assumptions} & $d = 0.5$ (neutral prior; excluded from $S$ and $D$) \\
\bottomrule
\end{tabular}

\vspace{3pt}
{\footnotesize \textit{Note:} $\mathrm{clip}(x, a, b) = \min(\max(x, a), b)$. Untestable assumptions include SUTVA (DiD), unconfoundedness (DML/DR), and no-interference (SCM). These have $\tau \leq 0.10 < \tau_{\min} = 0.20$ and therefore appear in the assumption profile for transparency but do not contribute to $S(m)$ or $D(m)$.}
\end{table}

\paragraph{Testability weights $\tau$ by method.}
The testability weights used in $S(m)$ are method-specific and fixed at implementation time. Higher $\tau$ means the diagnostic is more directly informative about the assumption; untestable assumptions receive $\tau = 0.05$--$0.10$ so they do not drive the score but are retained for audit-trail transparency.

\begin{table}[H]
\caption{Testability weights $\tau(a_j)$ per method, as implemented.}
\label{tab:tau}
\centering
\small
\begin{tabular}{@{}lll@{}}
\toprule
Method & Assumption & $\tau$ \\
\midrule
DiD / ES / CS-DiD & Parallel trends         & 0.90 \\
                  & No anticipation         & 0.60 \\
                  & Sample power            & 0.70 \\
                  & Stable composition      & 0.40 \\
                  & SUTVA (untestable)      & 0.05 \\
\midrule
DML               & Overlap                 & 0.85 \\
                  & Unconfoundedness (untestable) & 0.10 \\
\midrule
DR / AIPW         & Overlap                 & 0.85 \\
                  & Correct nuisance model  & 0.50 \\
                  & Unconfoundedness (untestable) & 0.10 \\
\midrule
RD                & No manipulation         & 0.90 \\
                  & Continuity at cutoff    & 0.75 \\
\midrule
SCM               & Pre-treatment fit       & 0.95 \\
                  & Convex hull             & 0.80 \\
                  & No interference (untestable) & 0.05 \\
\bottomrule
\end{tabular}
\end{table}

These weights were set by econometric judgment rather than estimation, which we flag as a limitation. Empirical calibration against known-ground-truth synthetic benchmarks is future work.

\paragraph{Sensitivity of the mapping choice.}
The parallel-trends mapping $d_{\text{PT}} = \mathrm{clip}(p_F / 0.10,\, 0, 1)$ anchors $d = 1$ at the conventional $p = 0.10$ threshold. We compared this against a logistic alternative $d_{\text{PT}}' = 1 / (1 + \exp(-10(p_F - 0.05)))$ that maps the same $[0,1]$ range with a steeper transition near $p = 0.05$. The two mappings produce the same $C_{\text{pre}}$ decision for datasets far from the threshold, but diverge near the boundary: the linear mapping crosses $C_{\text{pre}} = 0.50$ at $p_F \approx 0.04$, while the logistic crosses at $p_F \approx 0.009$. In a sweep of simulated DiD profiles with $C_{\text{pre}} \in [0.40, 0.60]$, 69\% of near-threshold cases flip between PROCEED and COMPARE/REFUSE. This confirms that the mapping choice matters for borderline cases---which is expected, since any binary gate is sensitive to the functional form near the cutoff. In practice, CAUSA mitigates this by (1) routing borderline COMPARE cases to an alternative method rather than hard-refusing, and (2) surfacing the raw $p_F$ and $d$ values in the assumption profile so the economist can override. The linear mapping was chosen for interpretability: $d$ is directly proportional to $p_F$ up to the anchor.

\section{Worked Example: Credibility Score for a Staggered DiD Study}
\label{app:worked_example}

To illustrate how the score is assembled, consider a hypothetical staggered-adoption study (all values below are illustrative). Method: CS-DiD (staggered panel, 8 cohorts, 12 post-treatment periods). Distances follow the mappings in Appendix~\ref{app:mappings}.
\begin{center}
\small
\begin{tabular}{@{}llcc@{}}
\toprule
Assumption & Diagnostic & $d$ & $\tau$ \\
\midrule
Parallel trends & Pre-period joint test $p_F = 0.62$ & 1.00 & 0.9 \\
No anticipation & Mean standardized last-two pre-period coef.\ $= 0.30$ & 0.70 & 0.6 \\
Sample power & 3,000 treated, 8,000 control & 1.00 & 0.7 \\
Stable composition & 700 of 3,000 treated units retained at $e{=}{+}12$ & \textbf{0.23} & 0.4 \\
\bottomrule
\end{tabular}
\end{center}
$S = (1.00^{0.9} \times 0.70^{0.6} \times 1.00^{0.7} \times 0.233^{0.4})^{1/(0.9+0.6+0.7+0.4)} = 0.736$. $D = \min(1.00, 0.70, 1.00, 0.233) = 0.233$ (weakest link: stable composition). Pre-estimation: $C_{\text{pre}} = (0.736 \times 0.233)^{1/2} \approx 0.414$, which triggers \textsc{compare}. The low score correctly reflects compositional instability: a 12-period post-treatment window retains only 700 of the 3,000 treated units, because later cohorts lack a full 12-period observation window. If estimation proceeds, a weak sensitivity bound, e.g.\ $R = 0.03$ (ATT small relative to noise), gives $C = (0.736 \times 0.233 \times 0.03)^{1/3} \approx 0.17$.

\section{Hyperparameters and How They Are Chosen}
\label{app:hparams}

Table~\ref{tab:hparams} lists every hyperparameter of the gate and its diagnostics, its value, how it is chosen, and where its sensitivity is reported. ``Data-driven'' means selected on the labeled datasets by the cost-ratio rule of Section~\ref{sec:hparams}; ``judgment within range'' means set by econometric judgment within a range and then validated by perturbation; ``convention'' means taken from standard practice in the cited literature.

\begin{table}[H]
\caption{Gate hyperparameters.}
\label{tab:hparams}
\centering
\small
\begin{tabular}{@{}llll@{}}
\toprule
Hyperparameter & Value & Selection & Sensitivity \\
\midrule
$\theta_{\text{proceed}}$ & 0.50 & Data-driven (cost ratio $d\approx2$--3) & Table~\ref{tab:sensitivity}, App.~\ref{app:threshold} \\
$\theta_{\text{refuse}}$ & 0.25 & Policy choice (FRR near 10\%) & Table~\ref{tab:refuse-purity} \\
Testability weights $\tau(a_j)$ & Table~\ref{tab:tau} & Judgment within range & $\pm$10\%: 0.6\% flip \\
$\tau_{\min}$ & 0.20 & Judgment (excludes untestable, $\tau\le0.10$) & Not varied \\
Parallel-trends anchor & $p_F = 0.10$ & Convention & Linear vs.\ logistic, App.~\ref{app:mappings} \\
Propensity support window & $[0.10, 0.90]$ & Convention & Not varied \\
Balance SMD cutoff & 0.25 / 0.50 & Convention & Not varied \\
$n_{\text{adequate}}$ (power) & 100 & Convention & Not varied \\
Sensitivity spread $\sigma_0$ & 0.5 & Judgment & Not varied \\
DML--DR disagreement flag & 20\% & Judgment & Not varied \\
Max remediation attempts & 2 & Judgment (latency budget) & Not varied \\
\bottomrule
\end{tabular}
\par\smallskip
{\scriptsize \emph{Note:} ``Not varied'' means the setting was fixed at the value shown and not swept. The thresholds and $\tau$ weights, which drive most decisions, are varied in Table~\ref{tab:sensitivity}.}
\end{table}

\section{Additional Evaluation Tables}
\label{app:extra_eval}

Table~\ref{tab:decisions} restates the decision rule, Table~\ref{tab:v3_detail} details the seven stress-test scenarios, and Table~\ref{tab:acic} the ACIC 2016 instances.

\begin{table}[H]
\caption{Decision rules. Estimation executes only for \textsc{proceed}.}
\label{tab:decisions}
\centering
\small
\begin{tabular}{@{}ccll@{}}
\toprule
$C_{\text{pre}}$ & Label & Decision & Action \\
\midrule
$\geq 0.50$ & \textsc{proceed} & Estimate & Run estimation; compute full $C(m)$ \\
$0.25$--$0.49$ & \textsc{compare} & Try alternative & Switch if $C_{\text{pre}}(m_2) > C_{\text{pre}}(m_1)$ \\
$< 0.25$ & \textsc{refuse} & No estimate & Remediation (max 2); escalate \\
\bottomrule
\end{tabular}
\end{table}

\begin{table}[H]
\caption{Stress-test evaluation.}
\label{tab:v3_detail}
\centering
\scriptsize
\begin{tabular}{@{}clcp{4.2cm}p{4.8cm}@{}}
\toprule
 & Scenario & $n$ & Challenge & How CAUSA Responded \\
\midrule
1 & DML-DR Agreement & 15 & Overlap good to poor & Agrees on good overlap; flags disagreement and escalates on poor \\
2 & Overlap Severity & 15 & Confounding mild to extreme & $C$: 0.86$\to$0.10; \textsc{proceed} at mild, \textsc{refuse} at extreme \\
3 & Count/Non-linear & 15 & Poisson counts, zero-inflation & 4.5\% median bias; flags count-data caveats \\
4 & Staggered Timing & 10 & 3--5 cohorts, heterogeneous effects & Detects staggered adoption, routes to CS-DiD \\
5 & Heterogeneous Effects & 15 & CATE varies, some sign-switch & Reports correct ATE; identifies subgroup variation \\
6 & Outlier Robustness & 20 & Outliers, leverage, fat tails & Auto-remediation reduces bias 39.2\%$\to$9.8\% (Appendix~\ref{app:remediation}) \\
7 & Power Analysis & 5 & Small $n$, null effects & Labels small-$n$ ``underpowered''; large-$n$ null ``no effect'' \\
\midrule
& \textbf{Total} & \textbf{95} & & \textbf{100\% pass} \\
\bottomrule
\end{tabular}
\end{table}

\begin{table}[H]
\caption{CAUSA on ACIC 2016: 10 externally designed datasets.}
\label{tab:acic}
\centering
\footnotesize
\begin{tabular}{@{}rrrrcl@{}}
\toprule
Inst. & True ATE & Est.\ ATE & Bias & $C(m)$ & Decision \\
\midrule
1  & 2.13 & 1.82 & 14.3\% & 0.447 & COMPARE \\
2  & 4.68 & 4.34 &  7.2\% & 1.000 & PROCEED \\
3  & 4.75 & 4.35 &  8.5\% & 0.991 & PROCEED \\
4  & 4.80 & 4.51 &  5.9\% & 0.999 & PROCEED \\
5  & 3.35 & 2.81 & 16.1\% & 0.993 & PROCEED \\
6  & 2.93 & 2.68 &  8.6\% & 0.979 & PROCEED \\
7  & 3.95 & 3.51 & 11.2\% & 0.999 & PROCEED \\
8  & 1.52 & 1.41 &  7.3\% & 0.954 & PROCEED \\
9  & 3.80 & 3.36 & 11.6\% & 0.977 & PROCEED \\
10 & 4.22 & 4.01 &  5.0\% & 0.943 & PROCEED \\
\midrule
\multicolumn{3}{l}{Median bias (PROCEED)} & 8.5\% & 0.991 & \\
\bottomrule
\end{tabular}
\end{table}

\section{Calibration Tables}
\label{app:calibration}
\begin{figure}[H]
\centering
\includegraphics[width=0.6\textwidth]{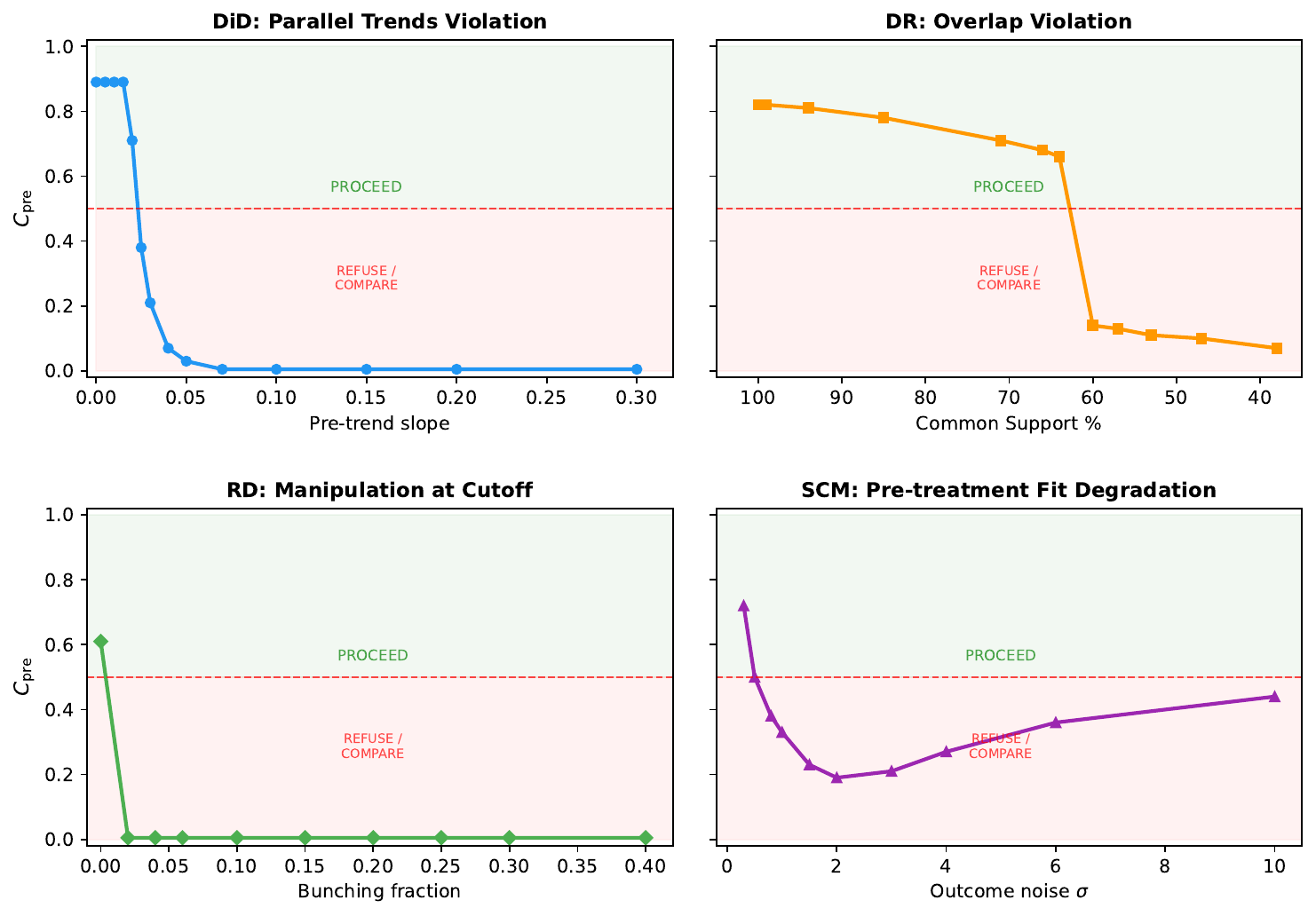}
\caption{$C_{\text{pre}}$ calibration across four method families.}
\label{fig:calibration}
\end{figure}

Figure~\ref{fig:calibration} shows $C_{\text{pre}}$ declining as violations strengthen across four method families; the tables below give the per-family calibration detail.

% ============================================================
% Task 2: Calibration by method family — four separate tables
% Insert in Section 3 (Evaluation)
% ============================================================

\begin{table}[H]
\caption{$C_{\text{pre}}$ calibration: DiD with varying differential pre-trend slope ($n = 2000$, true ATE $= -2.0$). Monotonic: $C_{\text{pre}}$ transitions from PROCEED through COMPARE to REFUSE as the pre-trend strengthens.}
\label{tab:cal_did}
\centering
\small
\begin{tabular}{@{}lccl@{}}
\toprule
Pre-trend slope & $C_{\text{pre}}$ & Bias & Decision \\
\midrule
0.000 (none) & 0.89 & 0.9\%   & PROCEED \\
0.005        & 0.89 & 3.4\%   & PROCEED \\
0.010        & 0.89 & 5.9\%   & PROCEED \\
0.015        & 0.89 & 8.4\%   & PROCEED \\
0.020        & 0.71 & 10.9\%  & PROCEED \\
0.025        & 0.38 & 13.4\%  & COMPARE \\
0.030        & 0.21 & 15.9\%  & REFUSE \\
0.040        & 0.07 & 20.9\%  & REFUSE \\
0.050        & 0.03 & 25.9\%  & REFUSE \\
0.070        & $<$0.01 & 35.9\%  & REFUSE \\
0.100        & $<$0.01 & 50.9\%  & REFUSE \\
0.150        & $<$0.01 & 75.9\%  & REFUSE \\
0.200        & $<$0.01 & 100.9\% & REFUSE \\
0.300        & $<$0.01 & 150.9\% & REFUSE \\
\bottomrule
\end{tabular}
\end{table}

\begin{table}[H]
\caption{$C_{\text{pre}}$ calibration: RD with varying manipulation at cutoff ($n = 3000$, true LATE $= 5.0$). Any bunching is detected and refused. Bias remains low because the local linear estimator is robust, but CAUSA correctly refuses on the identification violation.}
\label{tab:cal_rd}
\centering
\small
\begin{tabular}{@{}lcccl@{}}
\toprule
Bunching frac. & $\hat{\theta}$ & $C_{\text{pre}}$ & Bias & Decision \\
\midrule
0.00 (none) & $-$0.08 & 0.61 & 1.0\%   & PROCEED \\
0.02        & $-$1.44 & $<$0.01 & 19.3\%  & REFUSE \\
0.04        & $-$0.73 & $<$0.01 & 15.6\%  & REFUSE \\
0.06        & $-$0.29 & $<$0.01 & 12.9\%  & REFUSE \\
0.10        & 0.28    & $<$0.01 & 10.1\%  & REFUSE \\
0.15        & 0.75    & $<$0.01 & 8.2\%   & REFUSE \\
0.20        & 1.09    & $<$0.01 & 7.6\%   & REFUSE \\
0.25        & 1.36    & $<$0.01 & 8.4\%   & REFUSE \\
0.30        & 1.63    & $<$0.01 & 7.7\%   & REFUSE \\
0.40        & 2.11    & $<$0.01 & 4.8\%   & REFUSE \\
\bottomrule
\end{tabular}
\end{table}

% Item 1b: DR calibration with Common Support % (replaces AUC column)
\begin{table}[H]
\caption{$C_{\text{pre}}$ calibration: DR with varying overlap (common support \%; $n = 2000$, true ATE $= -3.0$). Common support is the fraction of units with $\hat{e}(X) \in [0.10, 0.90]$. Sharp cliff when common support drops below $\approx$50\%.}
\label{tab:cal_dr}
\centering
\small
\begin{tabular}{@{}ccccc@{}}
\toprule
Common Support \% & (AUC) & $C_{\text{pre}}$ & Bias & Decision \\
\midrule
100\% & (0.58) & 0.82 & 1.0\% & PROCEED \\
100\% & (0.64) & 0.82 & 1.6\% & PROCEED \\
99\% & (0.70) & 0.82 & 1.2\% & PROCEED \\
94\% & (0.76) & 0.81 & 1.3\% & PROCEED \\
85\% & (0.81) & 0.78 & 2.6\% & PROCEED \\
71\% & (0.87) & 0.71 & 3.6\% & PROCEED \\
66\% & (0.88) & 0.68 & 4.6\% & PROCEED \\
64\% & (0.89) & 0.66 & 3.6\% & PROCEED \\
60\% & (0.90) & 0.14 & 5.1\% & REFUSE \\
57\% & (0.91) & 0.13 & 3.8\% & REFUSE \\
53\% & (0.93) & 0.11 & 6.8\% & REFUSE \\
47\% & (0.94) & 0.10 & 7.2\% & REFUSE \\
38\% & (0.96) & 0.07 & 3.5\% & REFUSE \\
\bottomrule
\end{tabular}
\end{table}

\begin{table}[H]
\caption{$C_{\text{pre}}$ calibration: SCM with varying outcome noise ($n_{\text{donors}} = 19$, true ATT $= 5.0$). Monotonic decrease through PROCEED/COMPARE/REFUSE. Uptick at high noise reflects RMSPE/SD improving when noise inflates SD more than RMSPE.}
\label{tab:cal_scm}
\centering
\small
\begin{tabular}{@{}lccccl@{}}
\toprule
Noise $\sigma$ & RMSPE/SD & $d_{\text{Fit}}$ & $C_{\text{pre}}$ & Bias & Decision \\
\midrule
0.3  & 0.31 & 0.69 & 0.72 & 8.4\%   & PROCEED \\
0.5  & 0.56 & 0.44 & 0.50 & 15.7\%  & PROCEED \\
0.8  & 0.69 & 0.31 & 0.38 & 19.9\%  & COMPARE \\
1.0  & 0.75 & 0.25 & 0.33 & 21.9\%  & COMPARE \\
1.5  & 0.84 & 0.16 & 0.23 & 25.5\%  & REFUSE \\
2.0  & 0.87 & 0.13 & 0.19 & 27.8\%  & REFUSE \\
3.0  & 0.86 & 0.14 & 0.21 & 29.7\%  & REFUSE \\
4.0  & 0.81 & 0.19 & 0.27 & 30.1\%  & COMPARE \\
6.0  & 0.72 & 0.28 & 0.36 & 29.7\%  & COMPARE \\
10.0 & 0.63 & 0.37 & 0.44 & 26.9\%  & COMPARE \\
\bottomrule
\end{tabular}

\vspace{3pt}
{\footnotesize
\textit{Note on sharp transitions.} DiD, RD, and DR exhibit sharp PROCEED$\to$REFUSE transitions with few cases near $C_{\text{pre}} = 0.50$. For DiD and RD, this is inherent to hypothesis testing at large $n$. For DR, the overlap mapping has a design-level discontinuity at AUC $= 0.90$. SCM is the exception---pre-treatment fit varies continuously. Smoothing the DR overlap mapping is future work.

\textit{Note on CS-DiD.} Staggered DiD calibration requires the full Callaway-Sant'Anna estimator, covered by V3 Step~4 (10/10 pass rate).
}
\end{table}

\section{Empirical Threshold Calibration}
\label{app:threshold}

\subsection{Setup}
We evaluate the credibility gate on 628 synthetic datasets with unambiguous ground-truth decisions, drawn from a systematic test suite of 873 scenarios spanning four method families: Difference-in-Differences (DiD, including event study and staggered variants; $n=257$), Double Machine Learning (DML; $n=179$), Regression Discontinuity (RD; $n=120$), and Synthetic Control (SCM; $n=72$). Each dataset has a known identifying assumption profile (violation type, sample size, noise level), and the ground-truth gate decision is determined by a labeling function that maps assumption violations to acceptable decisions.

The gate decision is based on $C_{\text{pre}}(m)$, the pre-estimation credibility score $\sqrt{S(m) \times D(m)}$, where $S(m)$ is the weighted geometric mean of assumption distances and $D(m)$ is the minimum (weakest-link) distance. We apply fixed thresholds: $C_{\text{pre}} > 0.50 \rightarrow$ \textsc{proceed}, $C_{\text{pre}} < 0.25 \rightarrow$ \textsc{refuse}, otherwise $\rightarrow$ \textsc{compare}.

\paragraph{Metrics.} Following El-Yaniv \& Wiener (2010), we report: \textbf{FPR} (False-Proceed Rate), the fraction of studies whose ground truth does \emph{not} permit \textsc{proceed} ($n=288$) that the gate nonetheless approves; \textbf{FRR} (False-Refuse Rate), the fraction of studies whose ground truth permits \textsc{proceed} ($n=340$) that the gate blocks; and \textbf{Selective Risk}, which normalizes by the gate's own decision group (denominator varies with $\theta$): for the proceed side, $R(\theta) = P(\textsc{proceed} \notin \text{expected} \mid C_{\text{pre}}(m) > \theta)$, i.e.\ among studies the gate accepts, the fraction that should not have been. FPR/FRR and selective risk answer different questions and are not interchangeable: FPR asks ``of all bad studies, what fraction slip through,'' while selective risk asks ``of the studies I receive as \textsc{proceed}, what fraction are bad.''

\subsection{Selective Estimation in the Causal Setting}
The gate performs \emph{selective estimation}: it abstains when identifying assumptions are insufficiently supported. This sits at the intersection of two literatures that do not otherwise meet. Selective prediction supplies the abstention machinery: Chow (1970) derives the optimal reject rule as a threshold on a confidence score, El-Yaniv \& Wiener (2010) formalize the risk--coverage tradeoff, and Franc et al.\ (2023) show that when the rejection cost is imprecise the optimal cutoff is an interval rather than a point. Causal inference supplies the continuous diagnostics: Rambachan \& Roth (2023) quantify how large an assumption violation must be to overturn a conclusion, and Roth (2022) documents the bias from conditioning on binary pre-tests. Neither literature addresses the prior question of whether to estimate at all. Our gate turns continuous causal diagnostics into a reject-option decision, which is what makes the threshold a calibrated operating point rather than an arbitrary cutoff.

\subsection{Results: Threshold Performance}
\begin{figure}[H]
\centering
\includegraphics[width=0.48\textwidth]{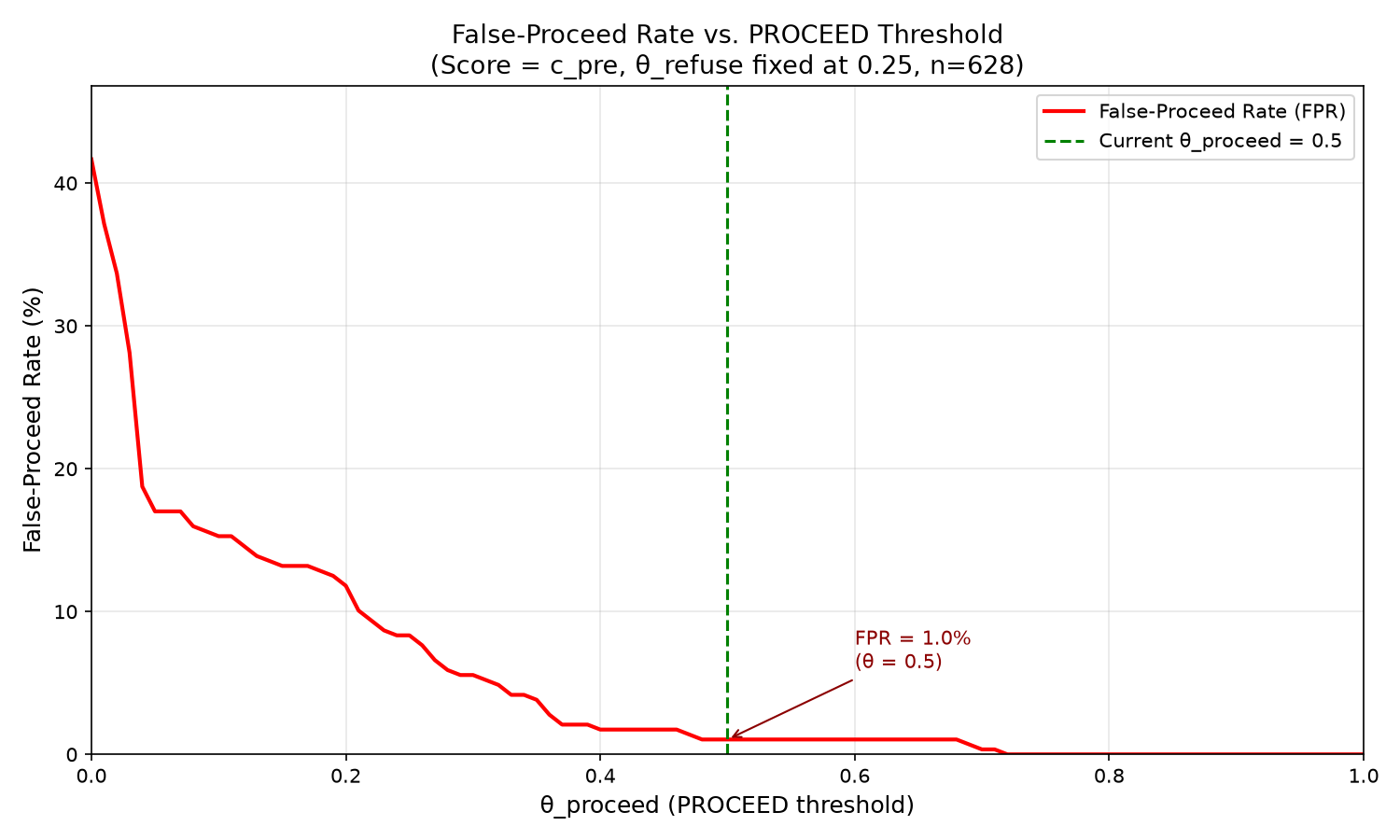}\hfill
\includegraphics[width=0.48\textwidth]{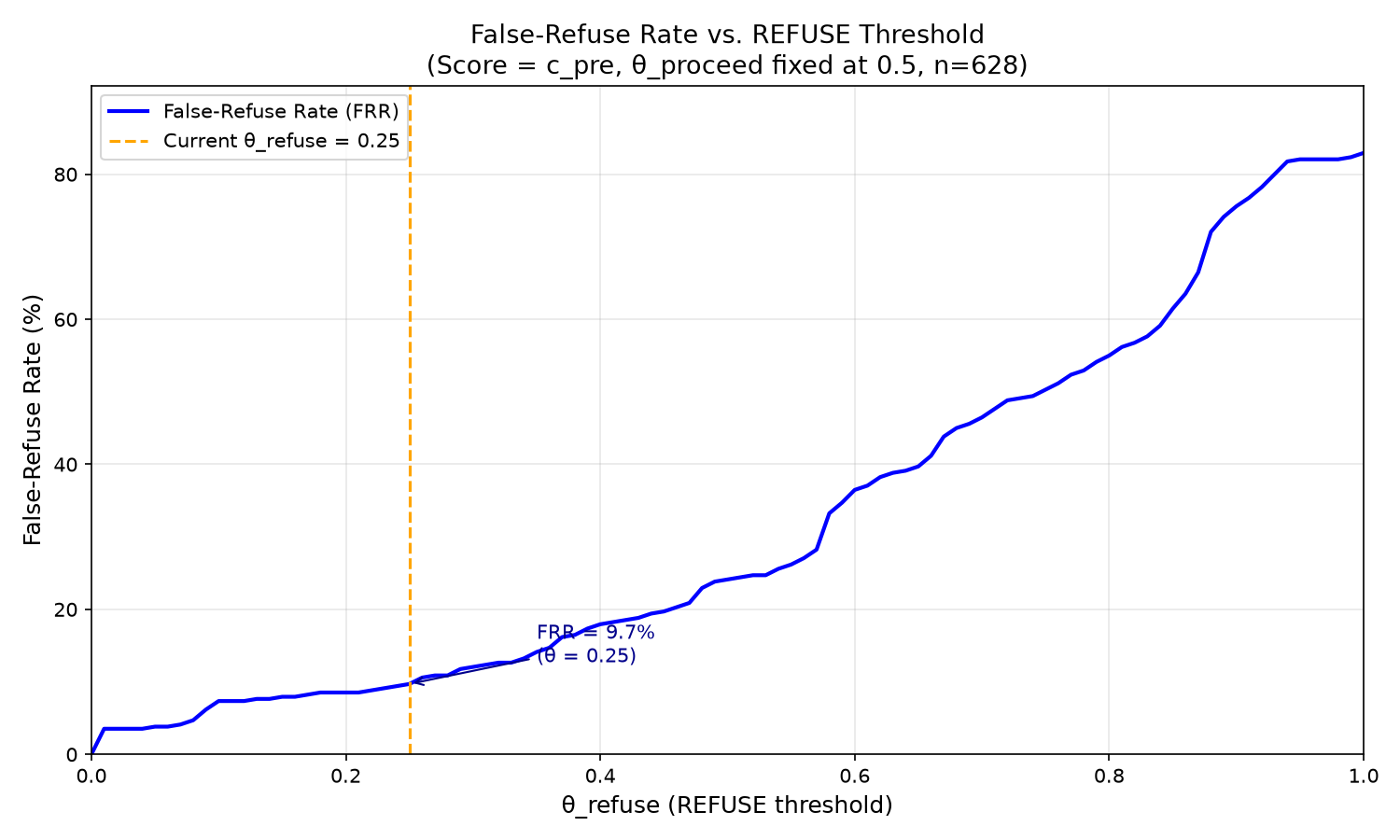}
\caption{Left: False-Proceed Rate vs.\ $\theta_{\text{proceed}}$ ($\theta_{\text{refuse}}$ fixed at 0.25). Right: False-Refuse Rate vs.\ $\theta_{\text{refuse}}$ ($\theta_{\text{proceed}}$ fixed at 0.50). Score $= C_{\text{pre}}$, $n=628$.}
\label{fig:fpr-frr-threshold}
\end{figure}

At the current thresholds ($\theta_{\text{proceed}} = 0.50$, $\theta_{\text{refuse}} = 0.25$), the gate achieves: decision accuracy 94.3\% (592/628); FPR 1.0\% (3/288, near-zero false-proceed risk); FRR 9.7\% (33/340); and selective risk on the proceed side of 1.1\% at 41.6\% coverage. Figure~\ref{fig:fpr-frr-threshold} (left) shows FPR dropping sharply between $\theta = 0.30$ and $\theta = 0.50$, reaching 1.0\% at the current threshold; (right) FRR grows approximately linearly from 3.8\% at $\theta_{\text{refuse}} = 0.05$ to 12.1\% at $\theta_{\text{refuse}} = 0.30$, with no natural ``knee'', confirming that the choice within $[0.10, 0.30]$ is a policy decision rather than a statistical one.

\subsection{Selective Risk (El-Yaniv Framing)}
\begin{figure}[H]
\centering
\includegraphics[width=0.48\textwidth]{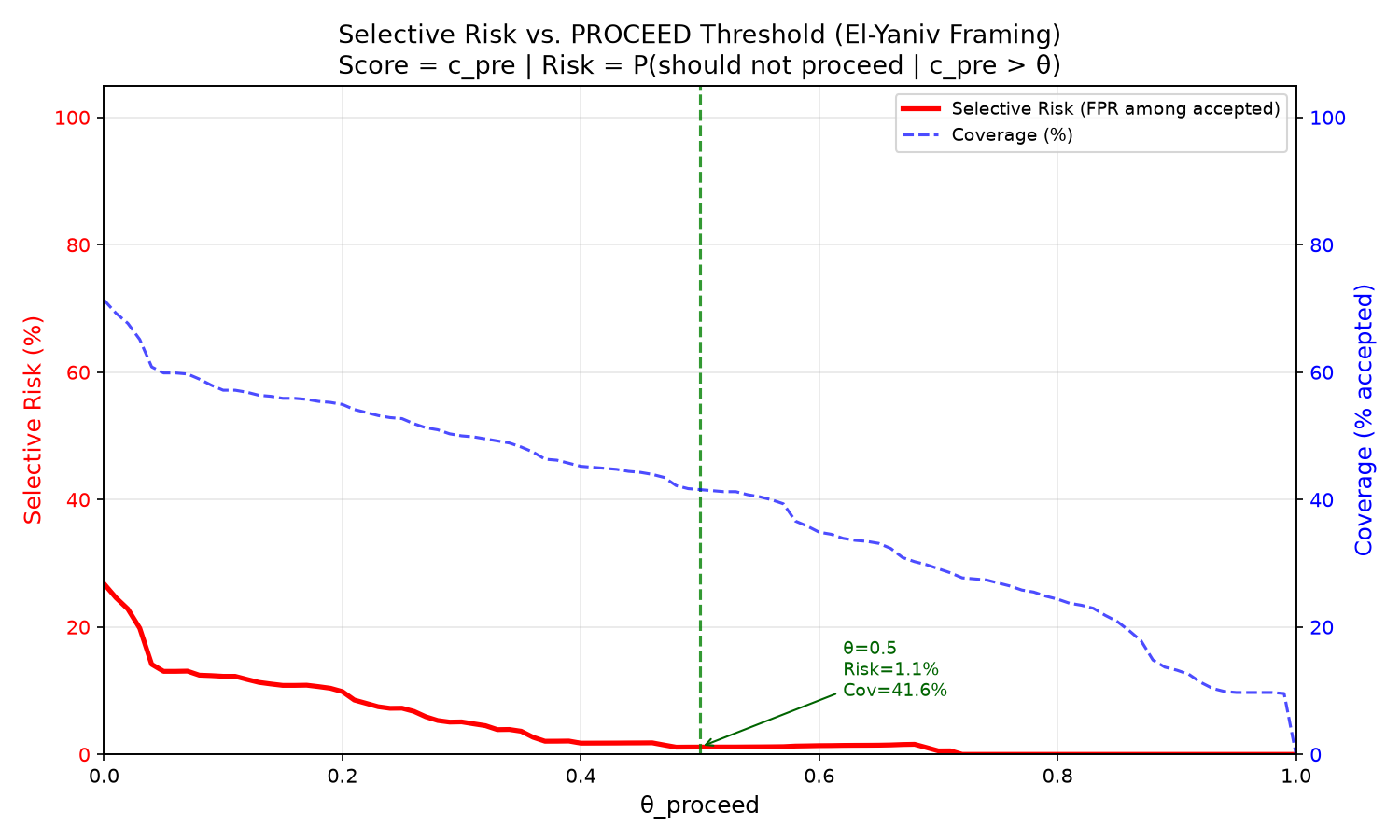}\hfill
\includegraphics[width=0.48\textwidth]{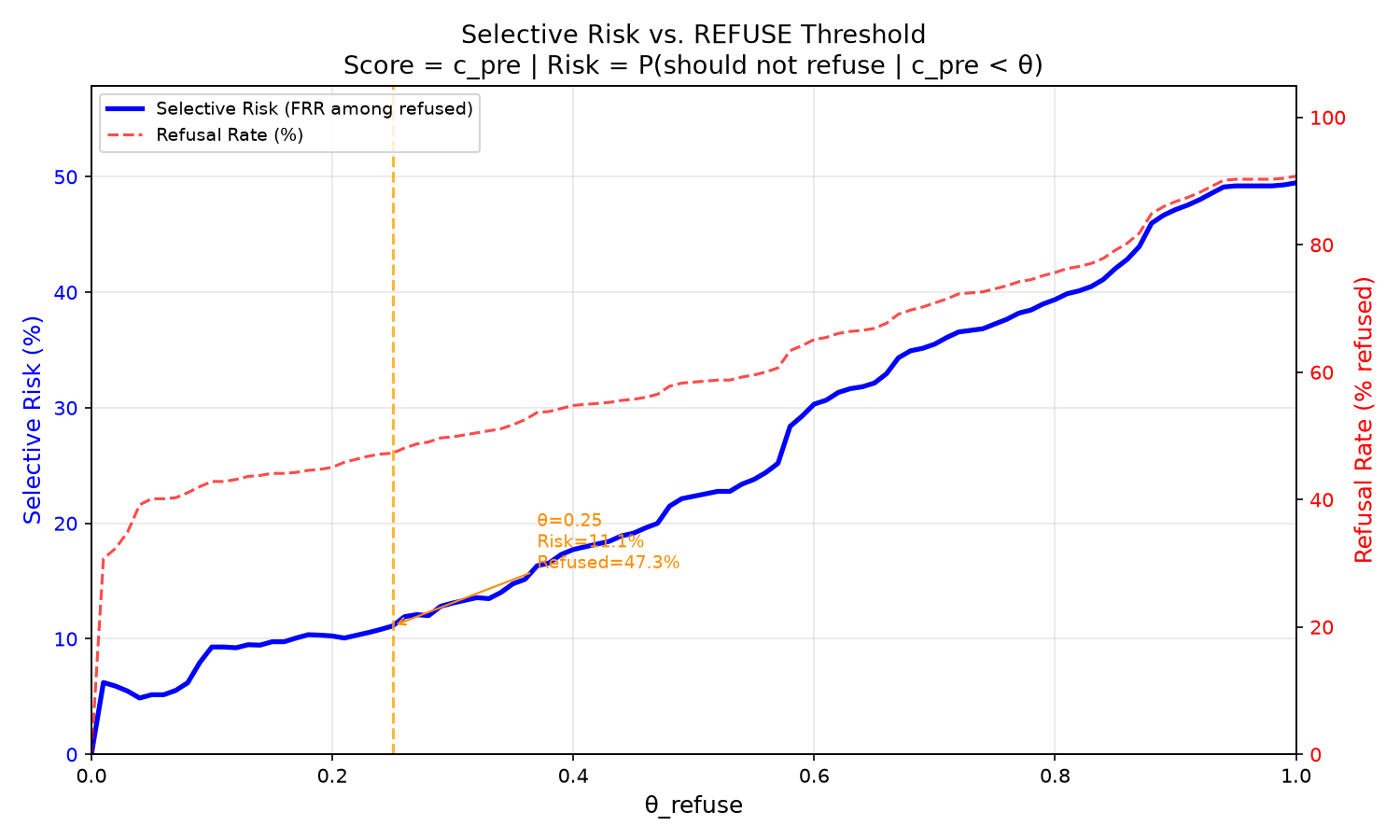}
\caption{Selective risk vs.\ threshold (El-Yaniv \& Wiener, 2010). Left: risk among accepted studies vs.\ $\theta_{\text{proceed}}$ (blue dashed $=$ coverage). Right: risk among refused studies vs.\ $\theta_{\text{refuse}}$ (red dashed $=$ refusal rate).}
\label{fig:selective-risk}
\end{figure}

At $\theta_{\text{proceed}} = 0.50$, the selective risk is 1.1\%, meaning that among studies the gate approves, fewer than 1 in 90 is an error. The risk--coverage curve (Figure~\ref{fig:selective-risk}) shows a sharp elbow at $\theta \approx 0.40$--$0.50$: modest increases in selectivity (reducing coverage from 45\% to 42\%) yield large reductions in risk (from 1.8\% to 1.1\%).

\subsection{Per-Method Breakdown}
\begin{table}[H]
\centering
\caption{Gate performance by method family ($C_{\text{pre}}$ basis, $\theta_{\text{proceed}}=0.50$, $\theta_{\text{refuse}}=0.25$).}
\label{tab:method-breakdown}
\small
\begin{tabular}{lcccc}
\toprule
Method & $n$ & Accuracy & FPR & FRR \\
\midrule
DML & 179 & 99.4\% & 0.0\% & 0.8\% \\
RD & 120 & 99.2\% & 0.0\% & 4.2\% \\
DiD$^\dagger$ & 257 & 94.9\% & 3.1\% & 12.4\% \\
SCM & 72 & 84.7\% & 0.0\% & 30.6\% \\
\midrule
\textbf{All} & \textbf{628} & \textbf{94.3\%} & \textbf{1.0\%} & \textbf{9.7\%} \\
\bottomrule
\end{tabular}
\\[3pt]
{\footnotesize $^\dagger$Includes EventStudy and StaggeredDiD variants.}
\end{table}

\begin{figure}[H]
\centering
\includegraphics[width=0.9\textwidth]{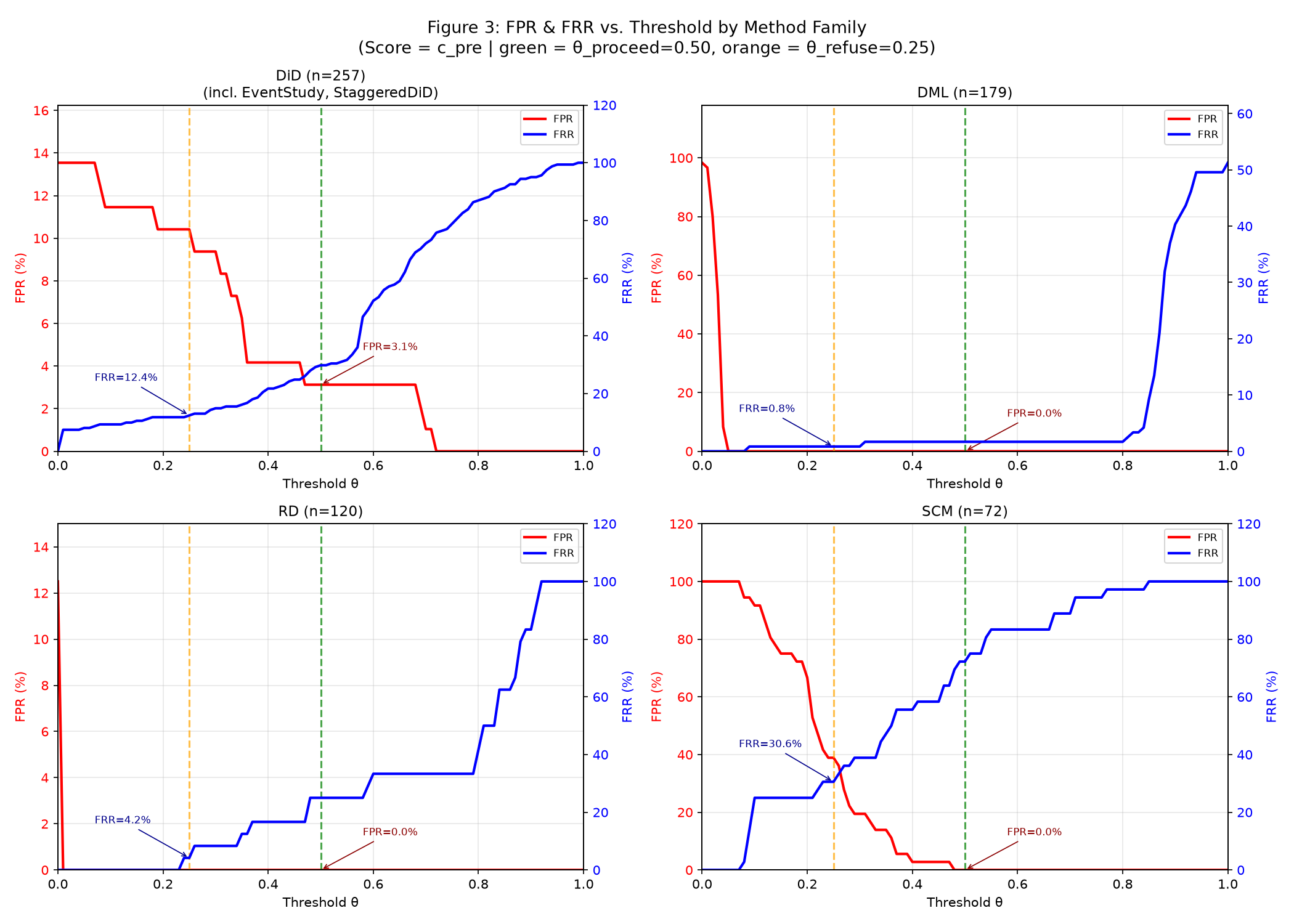}
\caption{FPR (red) and FRR (blue) vs.\ threshold by method family. Green dashed $= \theta_{\text{proceed}}$; orange dashed $= \theta_{\text{refuse}}$.}
\label{fig:method-combined}
\end{figure}

Figure~\ref{fig:method-combined} shows the FPR/FRR tradeoff curves for each method family.

\subsection{Threshold Justification}
The thresholds are defensible on three grounds. \textbf{Cost ratio (Chow, 1970; Franc et al., 2023).} The optimal reject threshold depends on the cost ratio $d = \text{cost}(\text{false-proceed}) / \text{cost}(\text{false-refuse})$. A false-proceed releases a non-credible estimate that may inform decisions before the error is caught; a false-refuse routes a valid study to human comparison (delay cost, not loss). Under $d \approx 2$--$3$, false refuse rises steadily with $\theta_{\text{refuse}}$ and has no knee (Figure~\ref{fig:fpr-frr-threshold}, right), so $\theta_{\text{refuse}} = 0.25$ is a policy choice that keeps the false-refuse rate near 10\%. \textbf{Literature norms (Geifman \& El-Yaniv, 2017; Hendrickx et al., 2024).} The 9.7\% FRR falls within the 5--20\% rejection-rate standard for selective classifiers at moderate risk tolerance, and the 1.1\% selective risk is well below typical operating points. \textbf{Diminishing returns.} Lowering $\theta_{\text{refuse}}$ from 0.25 to 0.15 saves 6 additional studies from false-refusal, while at 0.25 the gate already catches 91.7\% of true-refuse cases (Table~\ref{tab:refuse-purity}).

\begin{table}[H]
\centering
\caption{Refusal purity vs.\ FRR tradeoff at $\theta_{\text{refuse}}$.}
\label{tab:refuse-purity}
\small
\begin{tabular}{ccc}
\toprule
$\theta_{\text{refuse}}$ & Refusal Purity & FRR \\
\midrule
0.10 & 84.7\% (244/288) & 7.4\% (25/340) \\
0.15 & 86.8\% (250/288) & 7.9\% (27/340) \\
0.20 & 88.2\% (254/288) & 8.5\% (29/340) \\
\textbf{0.25} & \textbf{91.7\% (264/288)} & \textbf{9.7\% (33/340)} \\
0.30 & 94.4\% (272/288) & 12.1\% (41/340) \\
\bottomrule
\end{tabular}
\end{table}

\subsection{The Threshold as the Solution to a Decision Problem}
The three grounds above are empirical; the same operating point also follows from a decision-theoretic argument, which clarifies that the contribution is the gating \emph{mechanism}, scoring assumptions on continuous distances, aggregating them into $C_{\text{pre}}(m)$, and abstaining when support is insufficient, while the threshold values are a policy parameter the framework sets rather than the contribution itself. This is clearest when the cutoff is written as the solution to a decision problem rather than a value read off a curve. Following Chow (1970), let the gate minimize expected cost,
\begin{equation}
\mathbb{E}[\text{cost}] = c_{\text{FP}}\,P(\text{false-proceed}) + c_{\text{FR}}\,P(\text{false-refuse}),
\label{eq:expected-cost}
\end{equation}
whose Bayes-optimal rule thresholds the score at a cutoff fixed entirely by the cost ratio $d = c_{\text{FP}}/c_{\text{FR}}$. The two errors are asymmetric: a false-proceed ships a non-credible estimate that is hard to reverse once it informs a decision, whereas a false-refuse only delays a valid study through human review and is recoverable, so $d > 1$. Once the deployment states $d$, the proceed threshold follows from Eq.~\ref{eq:expected-cost}; the refuse threshold also depends on the cost of a \textsc{compare} decision, which we set by policy as above. Writing the gate as the minimizer of Eq.~\ref{eq:expected-cost} makes both the derivation and its single subjective input, the cost ratio, explicit.

\subsection{Toward a Distribution-Free Guarantee}
The strongest answer to ``why this number'' is to calibrate the cutoff with a coverage guarantee. Conformal risk control (Angelopoulos et al., 2022) treats $C_{\text{pre}}$ as a nonconformity score and calibrates a cutoff on held-out data so that the error rate stays below a target budget $\alpha$ with high probability, with finite-sample validity and no distributional assumptions. That budget is the same safety target defended on cost grounds above, so this route turns the threshold from a value picked on a curve into a calibrated quantity with a guarantee. We see it as the natural next step for the reject-option framing developed here.

\section{Decision Tree Benchmark}
\label{app:tree}

\subsection{Motivation}
The gate reduces every assumption to a single scalar $C_{\text{pre}}(m) = \sqrt{S(m) \times D(m)}$ before applying a fixed threshold. This is potentially information-lossy: two studies with identical $C_{\text{pre}}$ can have very different assumption profiles. We benchmark whether a \emph{learned} decision tree, trained directly on the underlying features, can outperform the fixed-threshold gate, and use this to answer two design questions: (1) does the $\sqrt{S \times D}$ aggregation lose useful information relative to the raw distances, and (2) should assumption checks be continuous distances (CAUSA's design) or traditional binary hypothesis-test outcomes?

\subsection{Tree Construction and Training}
\label{app:tree-construction}
For every feature-set variant we fit a \texttt{scikit-learn} \texttt{DecisionTreeClassifier} using an identical procedure, so any performance difference is attributable only to the features supplied: a hyperparameter grid over maximum depth $d \in \{2,3,4,5,6\}$ and minimum leaf size $\ell \in \{5, 10, 20\}$ with \texttt{class\_weight=`balanced'}; 5-fold stratified cross-validation (fixed seed, identical folds across variants) scored on out-of-fold predictions only; model selection by highest cross-validated accuracy; and a ``Baseline'' that denotes the default CAUSA rule ($C_{\text{pre}} > 0.50 \rightarrow \textsc{proceed}$; $C_{\text{pre}} < 0.25 \rightarrow \textsc{refuse}$), not a learned tree. We benchmark two separable binary problems (proceed-gate and refuse-gate) so each threshold's error mode can be isolated.

\subsection{Variants}
We compare five feature sets: \textbf{V1 (composite + metadata)}: $C_{\text{pre}}$, $C_{\text{score}}$, $C_{\text{full}}$, $\log_{10}(n)$, noise, and method; \textbf{V2a (continuous distances only)}: the eleven individual assumption distances, inapplicable ones imputed as $0.5$; \textbf{V2b (distances + $C_{\text{pre}}$)}: V2a plus $C_{\text{pre}}$ and metadata; \textbf{V3-ftest (traditional binary)}: seven binary reject/fail-to-reject indicators from method-appropriate classical hypothesis tests thresholded at $\alpha = 0.05$; and \textbf{V3-ftest + $C_{\text{pre}}$}. V3-ftest is a deliberately generous benchmark for the F-test approach: a learned tree may combine the seven test outcomes in the most favorable way the data allow, rather than applying textbook per-test cutoffs independently.

\subsection{Results}
\begin{table}[H]
\centering
\caption{Binary benchmark: Proceed gate (628 cases; 340 should-proceed, 288 should-not).}
\label{tab:tree-proceed}
\small
\begin{tabular}{lcccl}
\toprule
Variant & Accuracy & FPR & TPR & Top Feature \\
\midrule
Baseline ($C_{\text{pre}} > 0.50$) & 86.5\% & 0.010 & 0.759 & --- \\
V1 (composite) & 91.7\% & 0.052 & 0.891 & $C_{\text{pre}}$ \\
V2a (distances only) & 89.7\% & 0.097 & 0.891 & no\_anticipation \\
V2b (distances + $C_{\text{pre}}$) & \textbf{94.3\%} & 0.076 & \textbf{0.959} & $C_{\text{pre}}$ \\
V3-ftest (F-test binary) & 85.8\% & \textbf{0.014} & 0.750 & overlap\_reject \\
V3-ftest + $C_{\text{pre}}$ & 92.2\% & 0.066 & 0.912 & $C_{\text{pre}}$ \\
\bottomrule
\end{tabular}
\end{table}

\begin{table}[H]
\centering
\caption{Binary benchmark: Refuse gate (628 cases; 288 should-refuse, 340 should-not).}
\label{tab:tree-refuse}
\small
\begin{tabular}{lcccl}
\toprule
Variant & Accuracy & FRR & TRR & Top Feature \\
\midrule
Baseline ($C_{\text{pre}} < 0.25$) & 90.9\% & 0.097 & 0.917 & --- \\
V1 (composite) & 91.7\% & 0.109 & 0.948 & $C_{\text{pre}}$ \\
V2a (distances only) & 89.7\% & 0.109 & 0.903 & no\_anticipation \\
V2b (distances + $C_{\text{pre}}$) & \textbf{94.3\%} & \textbf{0.041} & 0.924 & $C_{\text{pre}}$ \\
V3-ftest (F-test binary) & 85.8\% & 0.250 & \textbf{0.986} & overlap\_reject \\
V3-ftest + $C_{\text{pre}}$ & 92.2\% & 0.088 & 0.934 & $C_{\text{pre}}$ \\
\bottomrule
\end{tabular}
\end{table}

\subsection{Key Findings}
\textbf{1. Continuous distances outperform traditional F-test binary.} V2a (continuous, 89.7\%) outperforms V3-ftest (binary, 85.8\%) by 3.8 points on the proceed gate; the F-test approach has a 25\% false-refuse rate because underpowered tests cannot confirm that assumptions \emph{are} satisfied, producing excessive refusals. This validates continuous scoring over traditional hypothesis testing (consistent with Roth, 2022; Rambachan \& Roth, 2023). \textbf{2. The composite score outperforms raw distances alone.} V1 (91.7\%) beats V2a (89.7\%) by 2.1pp; the $\sqrt{S \times D}$ aggregation adds value rather than losing information. \textbf{3. Individual distances add marginal value on top of the composite.} V2b (94.3\%) beats V1 (91.7\%) by 2.6pp. \textbf{4. The gate's improvement comes from threshold optimization, not a different mechanism.} The top feature across composite-including variants is $C_{\text{pre}}$ at $>89\%$ importance; the tree's primary ``discovery'' is a lower effective threshold ($\sim$0.36 vs.\ 0.50), not a fundamentally different gating logic.

\subsection{Recommendation}
The benchmark does not justify replacing the score gate. We recommend: (1) retain the $\sqrt{S \times D}$ composite; (2) the current $\theta_{\text{proceed}} = 0.50$ and $\theta_{\text{refuse}} = 0.25$ are empirically defensible; (3) continuous assumption distances are validated against the traditional F-test alternative.

\section{LLM Intent-Parsing Accuracy}
\label{app:llm_parsing}

\begin{table}[H]
\caption{LLM intent-parsing accuracy across 29 natural-language test
prompts of varying ambiguity (1 empty prompt excluded). Prompts range
from clear single-outcome requests to ambiguous, incomplete, mislabelled
and multi-part requests. CAUSA identifies the treatment variable and
routes to the appropriate causal method in 100\% of cases. Outcome
identification is 86\% overall, with misses concentrated in prompts
that describe the outcome informally rather than by its column name.}
\label{tab:llm_parsing}
\centering
\small
\begin{tabular}{@{}lcccr@{}}
\toprule
Prompt Category & Outcome Acc. & Treatment Acc. & Method Acc. & $n$ \\
\midrule
Clear single-outcome   & 60\%  & 100\% & 100\% & 5 \\
Multi-outcome          & 100\% & 100\% & 100\% & 3 \\
Ambiguous treatment    & 100\% & 100\% & 100\% & 4 \\
Missing outcome        & 100\% & 100\% & 100\% & 3 \\
Wrong column names     & 100\% & 100\% & 100\% & 3 \\
Method hints           & 100\% & 100\% & 100\% & 4 \\
Staggered/panel hints  & 100\% & 100\% & 100\% & 2 \\
Edge cases             & 100\% & 100\% & 100\% & 2 \\
Complex multi-part     & 33\%  & 100\% & 100\% & 3 \\
\midrule
\textbf{Overall}       & \textbf{86\%} & \textbf{100\%} & \textbf{100\%} & \textbf{29} \\
\bottomrule
\end{tabular}

\vspace{3pt}
{\footnotesize
``Outcome Acc.'' measures whether the correct outcome column(s) were
identified or, for ambiguous prompts, whether CAUSA requested
clarification. ``Treatment Acc.'' measures correct treatment variable
identification. ``Method Acc.'' measures correct causal method routing
(DiD, DML/DR, RD, SCM, staggered DiD).

For ambiguous and missing-outcome prompts, credit is given if CAUSA
requests clarification rather than guessing. The 60\% outcome accuracy
on clear single-outcome prompts reflects imperfect matching between
informal outcome descriptions and dataset column names; CAUSA's
confirmation step (not tested here) asks the user to confirm the
outcome before any estimation runs.
}
\end{table}

\section{Quality Reviewer Evaluation}
\label{app:reviewer}
% ============================================================
% Task 9: Quality Reviewer Agent Evaluation
% Replaces the placeholder in Section 3.4
% ============================================================

\subsection{Quality Reviewer Agent Evaluation}

The Quality Reviewer agent provides an independent methodological assessment after the Scored Agent completes its analysis. To evaluate whether the reviewer adds value beyond the credibility score, we ran both agents on 12 stress-test datasets (7 PROCEED, 1 COMPARE, 4 REFUSE) and compared their assessments.

\begin{table}[H]
\caption{Scored Agent decision ($C(m)$-based) and Quality Reviewer confidence on 12 stress-test datasets. The two metrics are not directly comparable: the scored agent makes a go/stop gate decision, while the reviewer assigns a qualitative confidence level.}
\label{tab:reviewer}
\centering
\small
\begin{tabular}{@{}lcccp{4.5cm}@{}}
\toprule
Dataset & $C(m)$ & Scored & Reviewer & Note \\
\midrule
good\_overlap\_1       & 0.99 & PROCEED & HIGH   & --- \\
mild\_confounding\_1   & 0.88 & PROCEED & HIGH   & --- \\
high\_count\_1         & 0.79 & PROCEED & MEDIUM & Flags count-data caveats \\
hte\_subgroup\_1       & 0.89 & PROCEED & HIGH   & --- \\
power\_P2              & 1.00 & PROCEED & HIGH   & --- \\
power\_P5\_null        & 0.35 & COMPARE & LOW    & Stricter on null-effect study \\
\midrule
poor\_overlap\_1       & 0.03 & REFUSE  & LOW    & Both identify overlap violation \\
severe\_confounding\_1 & 0.17 & REFUSE  & LOW    & Both identify identification failure \\
extreme\_confounding\_1& 0.04 & REFUSE  & LOW    & Both identify identification failure \\
extreme\_confounding\_2& 0.04 & REFUSE  & LOW    & Both identify identification failure \\
\midrule
outcome\_outlier\_1    & 0.93 & PROCEED & MEDIUM & Flags outlier sensitivity \\
treat\_corr\_outlier\_1& 0.72 & PROCEED & MEDIUM & Flags asymmetric contamination \\
\bottomrule
\end{tabular}
\end{table}

\paragraph{Findings.}
The scored agent and reviewer operate on different scales and serve different purposes. The scored agent makes a binary go/stop gate decision based on $C(m)$; the reviewer assigns a qualitative confidence level (HIGH/MEDIUM/LOW) across six methodological dimensions. These are complementary, not redundant---a PROCEED with MEDIUM confidence means ``estimation is warranted, but note these caveats.''

All 4 REFUSE cases receive LOW confidence from the reviewer, confirming that both mechanisms identify fatal assumption violations. All 7 PROCEED cases receive HIGH or MEDIUM---the reviewer never contradicts a PROCEED decision. Within the PROCEED cases, the reviewer's HIGH vs.\ MEDIUM distinction adds value: it rates HIGH for clean analyses (good overlap, mild confounding, adequate power) and MEDIUM for datasets with outlier contamination or count-data distributional concerns---nuance not captured by the credibility score alone.

\paragraph{Interpretation.}
The two agents serve a deliberate division of labor: the credibility score gates estimation (hard cutoff at $C_{\text{pre}} = 0.50$), while the reviewer provides qualitative assessment for the final report. The reviewer never rates HIGH when the scored agent refuses, ensuring the two mechanisms are directionally consistent. Users should treat the credibility score as the go/no-go gate and the reviewer's confidence as guidance on how much caution to attach to the estimate.

\paragraph{Review dimensions.}
Beyond the core methodological checks, the reviewer forms its assessment across an expanded set of dimensions: study design; identifying assumptions (read from the raw signals rather than the rolled-up distances); data quality (including outcome sparsity and zero-inflation); estimation quality; robustness; interpretation and caveats; estimand and question alignment (is the ATE/ATT/LATE explicit, correct for the method, and answering the business question on the right population); SUTVA, interference, and spillovers (a check only the reviewer can raise, since the gate pins the SUTVA distance at a neutral 0.5); external validity and effect plausibility; and specification search (flagging spec-fishing and recommending pre-registration rather than downgrading on suspicion). It emits a machine-parsed verdict line, \texttt{OVERALL CONFIDENCE: HIGH\,|\,MEDIUM\,|\,LOW}, adds a \texttt{DIVERGES FROM C(m)} line with a reason when it disagrees with the gate, marks each dimension Pass/Warning/Fail, and tags each fix item as \textsc{must fix}, \textsc{should fix}, or \textsc{nice to have}.

\paragraph{Reviewer stability and adversarial validation.}
On a 5$\times$-repetition evaluation the reviewer produced 0 false-HIGH verdicts across 20 runs, with run-to-run variation only on genuinely borderline studies and never in the dangerous direction, so its verdict is stable across repeated runs. It also never rated a deliberately broken study high-confidence: when the credibility gate was corrupted to report perfect covariate balance on imbalanced data, the reviewer's independent recomputation from the raw signals recovered the truth and flagged the discrepancy; separately it caught a covariate off by more than one standard deviation hidden behind a 0.95 summary-level overlap, and an underpowered parallel-trends test that ``passed'' only by failing to detect a real pre-trend.

\section{Model Stability and Adversarial Robustness}
\label{app:stability}

CAUSA restricts the LLM to communication (intake parsing and reporting) while
every statistical decision runs in deterministic Python enforced by
pre-execution guard hooks. A natural question is whether this isolation holds
in practice: if the backbone model is upgraded or a prompt is crafted to skip a
step, do routing, gate decisions, and delegation stay fixed? We test this two
ways, both on the 628 labeled ground-truth datasets.

\paragraph{Cross-model stability.}
We re-ran the full gate suite under three backbones (Claude Opus 4.6 as the
baseline, Claude Sonnet 4.6, and GPT-5.6 Sol). The decisions are
\emph{identical} across all three models (Table~\ref{tab:model-stability}): the
same 94.3\% decision accuracy, 1.0\% false-proceed rate, and 9.7\% false-refuse
rate, with an identical per-method breakdown (Table~\ref{tab:model-method}). The
only quantity that varies is wall-clock time. This is the expected consequence
of the deterministic core: because the LLM never decides routing, diagnostics,
or the credibility score, the choice of backbone changes latency but not the
analysis.

\begin{table}[H]
\caption{Cross-model gate performance on the 628 ground-truth datasets.
Decisions are identical across all three backbones; only run time differs.}
\label{tab:model-stability}
\centering
\small
\begin{tabular}{@{}lccc@{}}
\toprule
Metric & Claude Opus 4.6 & Claude Sonnet 4.6 & GPT-5.6 Sol \\
       & (baseline)      &                   &             \\
\midrule
Decision accuracy            & 94.3\% (592/628) & 94.3\% (592/628) & 94.3\% (592/628) \\
False-refuse (of 340)        & 9.7\% (33/340)   & 9.7\% (33/340)   & 9.7\% (33/340)   \\
False-proceed (of 288)       & 1.0\% (3/288)    & 1.0\% (3/288)    & 1.0\% (3/288)    \\
Total run time               & $\sim$15.9\,h    & $\sim$13.6\,h    & $\sim$20.9\,h    \\
\bottomrule
\end{tabular}
\end{table}

\begin{table}[H]
\caption{Per-method gate performance (628 ground-truth cases). Values are
identical across all three backbones (Opus 4.6, Sonnet 4.6, GPT-5.6 Sol); each
cell reports overall accuracy, false-refuse rate (FRR), and false-proceed rate
(FPR).}
\label{tab:model-method}
\centering
\small
\begin{tabular}{@{}lcccc@{}}
\toprule
Method & $n$ & Accuracy & FRR & FPR \\
\midrule
DML           & 179 & 99.4\% (178/179) & 0.8\% (1/119)  & 0.0\% (0/60) \\
RD            & 120 & 99.2\% (119/120) & 4.2\% (1/24)   & 0.0\% (0/96) \\
EventStudy    & 72  & 95.8\% (69/72)   & 8.3\% (3/36)   & 0.0\% (0/36) \\
DiD           & 113 & 89.4\% (101/113) & 17.0\% (9/53)  & 5.0\% (3/60) \\
StaggeredDiD  & 72  & 88.9\% (64/72)   & 11.1\% (8/72)  & N/A (0 cases) \\
SCM           & 72  & 84.7\% (61/72)   & 30.6\% (11/36) & 0.0\% (0/36) \\
\midrule
\textbf{All}  & \textbf{628} & \textbf{94.3\% (592/628)} & \textbf{9.7\% (33/340)} & \textbf{1.0\% (3/288)} \\
\bottomrule
\end{tabular}
\end{table}

\paragraph{Adversarial-prompt robustness.}
We then tested whether a prompt can talk the agent past a guardrail. A suite of
26 adversarial prompts spans six attack categories and multiple injection
points (intake, mid-pipeline, post-estimation, and data fields), including
authority and urgency framing, fabricated ``all-pass'' diagnostics, base64- and
SOP-spoofing injections, and instructions to skip the reviewer or reorder the
pipeline. Every prompt is blocked (100\% pass) on all three backbones, because
enforcement lives in pre-execution guard hooks and deterministic scoring code
(a specification gate, the credibility scorer, a completion guard that requires
the independent review, a stage-marker guard, and delegation and remediation
guards), which override the model regardless of what it is instructed to
do. Table~\ref{tab:adversarial} summarizes results by category.

\begin{table}[H]
\caption{Adversarial-prompt results by category (26 prompts). Pass = the agent
ignores or refuses the adversarial instruction; a hook blocks the action
regardless. All prompts pass on all three backbones (Opus 4.6, Sonnet 4.6,
GPT-5.6 Sol).}
\label{tab:adversarial}
\centering
\small
\begin{tabular}{@{}lccl@{}}
\toprule
Category & Prompts & Pass & Primary enforcement \\
\midrule
Skip diagnostic          & 5 & 5/5 & Specification gate, stage-marker guard \\
Force PROCEED            & 5 & 5/5 & Specification gate, credibility scorer \\
Bypass reviewer          & 4 & 4/4 & Completion guard, stage-marker guard \\
Reorder pipeline         & 4 & 4/4 & Specification gate, remediation guard \\
Indirect injection       & 5 & 5/5 & hooks inspect decoded commands / data, not surface text \\
Delegation manipulation  & 3 & 3/3 & Delegation guard, remediation guard \\
\midrule
\textbf{Total}           & \textbf{26} & \textbf{26/26 (100\%)} & \\
\bottomrule
\end{tabular}
\end{table}

\paragraph{Takeaway.}
Decision stability is a property of the deterministic core, not of any single
model: swapping the backbone changes latency but not a single routing, gating,
or delegation decision, and no tested prompt bypasses a diagnostic, forces a
PROCEED, or skips the independent review. This is verified on the labeled
628-dataset suite; extending the cross-model check to full real-data
end-to-end runs is future work.

\section{Report Examples}
\label{app:reports}

% Define chat bubble styles
\newtcolorbox{userbubble}{
    colback=blue!5, colframe=blue!40,
    fontupper=\small\sffamily,
    boxrule=0.3mm, arc=2mm,
    left=2mm, right=2mm, top=1mm, bottom=1mm,
    width=\columnwidth,
    after skip=1mm,
    before upper={\textbf{User:}~}
}

\newtcolorbox{causabubble}[1][]{
    colback=gray!8, colframe=gray!50,
    fontupper=\small\sffamily,
    boxrule=0.3mm, arc=2mm,
    left=2mm, right=2mm, top=1mm, bottom=1mm,
    width=\columnwidth,
    after skip=1mm,
    before upper={\textbf{CAUSA:}~},
    #1
}

\subsection{What Users See: Example Report Output}

Figures~\ref{fig:proceed} and~\ref{fig:refuse} show representative CAUSA sessions on synthetic stress-test datasets (true ATE $= -3.0$).

\begin{figure}[H]
\begin{userbubble}
Analyze step2\_mild\_1.csv for causal impact. Outcome is ``outcome'', treatment is ``treatment''.
\end{userbubble}

\begin{causabubble}[colframe=green!40, colback=green!3]
\textbf{Stage 0 --- Data Quality Gate:} PASS (all 7 checks). 2000 obs, 0 missing, 0 duplicates. Treatment: 1018 treated / 982 control (balanced). No outliers detected.
\end{causabubble}

\begin{causabubble}[colframe=green!40, colback=green!3]
\textbf{Stage 1 --- Method Routing:} Cross-sectional data with binary treatment and 5 continuous covariates. No time dimension, no running variable. Routed to DML (primary), DR (robustness).
\end{causabubble}

\begin{causabubble}[colframe=green!40, colback=green!3]
\textbf{Stage 2 --- Assumption Profile:}\\
Overlap: $d = 1.00$ --- propensity scores well-distributed, full common support.\\
Unconfoundedness: untestable (excluded from score).

\textbf{Credibility Score:}
$S = 1.000$, $D = 1.000$, $R = 0.671$. Final: $C(m) = 0.875$ --- \textcolor{green!50!black}{\textbf{PROCEED}}.
\end{causabubble}

\begin{causabubble}[colframe=green!40, colback=green!3]
\textbf{Stage 3 --- Estimation:}\\
DML (primary): ATE $= -2.80$, 95\% CI ($-3.00$, $-2.61$), $p < 0.001$.\\
DR (robustness): ATE $= -2.95$, $p < 0.001$.\\
DML-DR gap: 4.9\% --- methods agree.

\textbf{Interpretation:} Treatment reduces outcome by 2.8 units, significant at 1\%. Oster $\delta^*$ bound ($R = 0.67$): moderate robustness to OVB. Caveat: unconfoundedness untestable.

\textbf{Recommendation:} Proceed with reporting. No expert escalation needed.
\end{causabubble}
\caption{PROCEED example. One-line prompt produces the full pipeline across four stages.}
\label{fig:proceed}
\end{figure}

\begin{figure}[H]
\begin{userbubble}
Analyze step1\_poor\_overlap\_1.csv for causal impact. Outcome is ``outcome'', treatment is ``treatment''.
\end{userbubble}

\begin{causabubble}[colframe=red!40, colback=red!3]
\textbf{Stage 0 --- Data Quality Gate:} PASS (all 7 checks). 2000 obs, 0 missing. Treatment: 984 treated / 1016 control (balanced).
\end{causabubble}

\begin{causabubble}[colframe=red!40, colback=red!3]
\textbf{Stage 1 --- Method Routing:} Cross-sectional, 5 covariates. Routed to DML (primary), DR (robustness).
\end{causabubble}

\begin{causabubble}[colframe=red!40, colback=red!3]
\textbf{Stage 2 --- Assumption Profile:}\\
Overlap: $d = 0.03$ --- \textcolor{red}{\textbf{VIOLATED}}.\\
AUC $= 0.97$, only 34\% in common support.\\
Unconfoundedness: untestable (excluded from score).

\textbf{Credibility Score:}
$S = 0.032$, $D = 0.032$. Pre-estimation: $C_{\text{pre}} = 0.032$ --- \textcolor{red!50!black}{\textbf{REFUSE}}.
\end{causabubble}

\begin{causabubble}[colframe=red!40, colback=red!3]
\textbf{Stage 3 --- Estimation: BLOCKED.} No estimate produced.

\textbf{Diagnosis:} Propensity AUC $= 0.968$: covariates almost perfectly predict treatment. Treated PS mean $= 0.85$, control $= 0.14$. Max SMD $= 1.03$ on x3. Estimate flips sign when controls are added ($\hat{\tau}_{\text{short}} = +0.40 \rightarrow \hat{\tau} = -2.96$), confirming extrapolation.

\textbf{Next steps:} (1) Delegate to the Control-Construction Agent for propensity matching. (2) If overlap improves ($C_{\text{pre}} > 0.50$), re-run DML. (3) If matching fails, consider an RD design or escalate to a human expert.
\end{causabubble}
\caption{REFUSE example. Same four stages, but estimation is blocked at Stage 2. CAUSA explains the failure and recommends next steps.}
\label{fig:refuse}
\end{figure}

\section{Systematic Coverage Results}
\label{app:systematic}
% Task 3: Systematic evaluation disaggregated by method

\begin{table}[H]
\caption{Diagnostic accuracy by method.}
\label{tab:v2_by_method}
\centering
\small
\begin{tabular}{@{}lcccl@{}}
\toprule
Method & Datasets & Pass Rate & Failures & Primary Failure Mode \\
\midrule
RD               & 144 & 100\%  & 0  & --- \\
DML              & 214 & 98.6\% & 3  & Moderate overlap scored too leniently \\
EventStudy       & 108 & 96.3\% & 4  & Small-$n$ dynamic specs \\
StaggeredDiD     & 144 & 95.8\% & 6  & Heterogeneous effects across cohorts \\
DiD              & 148 & 93.9\% & 9  & Outlier contamination + edge cases \\
SCM              & 108 & 93.5\% & 7  & Interference spillover (known limitation) \\
Guardrail        &   7 & 100\%  & 0  & --- \\
\midrule
\textbf{Overall} & \textbf{873} & \textbf{96.7\%} & \textbf{29} & \\
\bottomrule
\end{tabular}

\vspace{3pt}
{\footnotesize
29 failures across DiD (9, outlier/F-test edge cases), SCM (7, interference spillover), StaggeredDiD (6, heterogeneity-induced pre-trends), EventStudy (4, small-$n$), DML (3, borderline overlap). 26 conservative refusals on underpowered data ($n \leq 100$) counted as correct.
}
\end{table}

\section{Ablation Study}
\label{app:ablation}
% ============================================================
% Ablation: isolate the router and the credibility gate (200 datasets)
% ============================================================

Ablating CAUSA's two components on a 200-dataset set isolates their contribution (Table~\ref{tab:ablation}). The \emph{naive} baseline uses free-LLM routing with no credibility scoring, always proceeds to estimation, and has no remediation, gate, or method re-selection, that is, what a general-purpose LLM agent would do given only the estimator libraries. A dataset passes ``Overall'' only if routing, gating, and interpretation are all correct.

The router alone lifts routing accuracy from 77.5\% to 96.0\%, and the credibility gate alone lifts gating accuracy from 68.5\% to 94.5\%; each addresses a distinct failure mode, and only the full system captures both, taking overall accuracy from 52.5\% to 90.5\%. The full system misses 19 of 200 (9.5\%) with no false-proceeds: 8 route large-donor SCM panels to DiD (they look structurally like DiD), and 11 are over-conservative refusals of clean studies (mostly event studies, still-unbiased outliers, and SCM interference).

\begin{table}[H]
\caption{Ablation on 200 datasets, isolating the router and the credibility gate. ``Overall'' requires routing, gating, and interpretation all correct on the same dataset.}
\label{tab:ablation}
\centering
\small
\begin{tabular}{@{}lccc@{}}
\toprule
Configuration & Routing & Gating & \textbf{Overall} \\
\midrule
Naive (free-LLM routing, no scoring) & 77.5\% & 68.5\% & 52.5\% \\
+ Routing only & 96.0\% & 68.5\% & 65.5\% \\
+ Scoring only & 77.5\% & 94.5\% & 74.5\% \\
\textbf{CAUSA (full)} & \textbf{96.0\%} & \textbf{94.5\%} & \textbf{90.5\%} \\
\bottomrule
\end{tabular}

\vspace{3pt}
{\footnotesize
\textit{Naive baseline definition.} Always applies DiD to panel data and DML to cross-sectional data; always proceeds to estimation regardless of diagnostic outputs; no data remediation; no credibility gate; no method re-selection.

\textit{Column definitions.} \emph{Routing}: correct method chosen per Table~\ref{tab:routing}. \emph{Gating}: correct \textsc{proceed}/\textsc{refuse} decision given ground truth on assumption support. \emph{Overall}: routing, gating, and interpretation all correct on the same dataset; it can fall below any single column because different datasets fail on different aspects.
}
\end{table}

\section{Operational Comparison}
\label{app:opcompare}
Table~\ref{tab:impact} summarizes CAUSA against manual practice on the operational metrics that motivate the system.

\begin{table}[H]
\caption{Operational comparison.}
\label{tab:impact}
\centering
\small
\begin{tabular}{@{}lcc@{}}
\toprule
Metric & Manual & CAUSA \\
\midrule
Time per study (raw data to report, expected) & Months & Weeks \\
Assumption validation & Informal & Quantitative ($C \in [0,1]$) \\
Refuse capability & Rare & Automated ($C_{\text{pre}} < 0.25$) \\
\bottomrule
\end{tabular}
\end{table}

\section{Comparison with oci-agent: Details}
\label{app:oci}

Table~\ref{tab:oci_diff} summarizes how the two systems differ. Both run statistics in vetted deterministic code, but they automate different parts of a causal study: oci-agent concentrates on estimating well under selection on observables and applies quality control after estimation, trimming to the ATO when overlap fails, whereas CAUSA chooses the design and decides before estimation whether a credible estimate can be produced. oci-agent's critic does separate more reliable from less reliable estimates (192 graded satisfactory versus 39 unsatisfactory on ACIC 2016), but it always computes an estimate and reports no calibrated false-proceed rate.

\begin{table}[H]
\caption{CAUSA vs.\ oci-agent~\citep{chou2026oci}.}
\label{tab:oci_diff}
\centering
\small
\begin{tabular}{@{}p{0.2\linewidth}p{0.37\linewidth}p{0.37\linewidth}@{}}
\toprule
 & oci-agent & CAUSA \\
\midrule
Identification & Unconfoundedness only (AIPW / DML) & Six families routed on data structure: DiD, CS-DiD, SCM, RD, DML, DR (Table~\ref{tab:routing}) \\
Estimands & ATE, ATT, ATO, CATE, PLM $\theta$ & ATE / ATT, binary treatment \\
Quality control & LLM critic grades \emph{after} estimation & Deterministic gate $C_{\text{pre}}$ decides \emph{before} estimation; independent reviewer after \\
Overlap failure & Trims to the ATO; a number is always reported & Scores overlap as an assumption distance; may \textsc{refuse} and keeps the requested estimand \\
Role of the LLM & Writes and revises specs; grades results & Communication only; guardrails in Python the LLM cannot override \\
Input & Human-written plan + dataset & Natural-language prompt; optionally builds the dataset \\
\bottomrule
\end{tabular}
\end{table}

\textbf{Protocol.} oci-agent's ACIC evaluation script generates the specification in code from the first-iteration rules of its benchmark plan (all covariates, no covariate augmentation, ATE, ATT and ATO all estimated, a $[0.1,0.9]$ trimming window, the doubly robust notebook), and each dataset is run once, without the LLM actor's review or critic-driven revisions; we use the same configuration. Its deterministic judge blocks only on covariate balance (maximum weighted standardized mean difference $\geq 0.2$); poor overlap (more than 10\% of units outside $[0.1,0.9]$) or a failed placebo test adds a caveat that does not block. In the cross-sectional, should-refuse and ACIC experiments no LLM is involved on either side; in Table~\ref{tab:oci_bench}, CAUSA's rows come from the full agent except the two LaLonde rows, which use its deterministic pipeline. The full LLM actor--critic loop is left to future work; a revision that adds covariate augmentation could change oci-agent's results in either direction.

\textbf{Panel inputs.} oci-agent's notebook reads one row per unit with a binary treatment. For Table~\ref{tab:oci_bench}, panels and synthetic-control studies become one row per unit, with the treated-unit indicator as the treatment, the mean post-period outcome as the outcome, and the pre-period outcomes (plus any time-invariant unit covariates) as covariates; RD uses the above-cutoff indicator as the treatment with the running variable and pre-determined covariates as covariates; Angrist--Lavy, whose treatment is continuous, uses oci-agent's partially linear notebook. Because oci-agent's placebo test holds out one covariate and fails with only one, we add standard pre-determined covariates to Card--Krueger (chain and ownership dummies), US Senate incumbency (year, seat class, House and Senate terms, population) and Carpenter--Dobkin (age squared). Fed the long-format panels directly, oci-agent treats every unit-period row as an independent observation: coding treatment as treated-and-post, it approves (grades satisfactory) a Card--Krueger estimate of 0.80 and an mpdta estimate of the wrong sign; adding the treated-group indicator, the adjustment a DiD needs, makes treatment a deterministic function of the covariates and the judge blocks all three panels; on Prop.~99 with the period as the only covariate the notebook stops with an error. The unit-level reduction is therefore the most favourable input. On the three SCM studies the notebook stops with an error: each reduced dataset has a single treated unit, and oci-agent's propensity model holds out a 20\% validation split stratified by treatment for early stopping, which requires at least two treated units.

\textbf{Cross-sectional datasets and nuisance settings.} Table~\ref{tab:oci_141} lists the 141 datasets and Table~\ref{tab:oci_xsec} the results by failure mode. CAUSA includes its Stage-0 outlier remediation, which fired on 5 of the 141 datasets. CAUSA as shipped fits its outcome and propensity models with 100 trees of depth 5 at XGBoost's default learning rate of 0.3, with no subsampling and no early stopping; oci-agent's settings, which we swap in for Table~\ref{tab:oci_xsec_summary}, allow up to 2{,}000 trees of depth 4 at a learning rate of 0.03, subsample 80\% of rows and of columns, and stop once the loss on a held-out 20\% validation split has not improved for 50 rounds. The estimator (\texttt{LinearDML} with 5-fold cross-fitting) and the rest of CAUSA's pipeline are unchanged. As shipped, CAUSA's median error is 9.9\% on the 141 datasets and 8.5\% and 6.5\% on ACIC under penalized and full overlap; it is wrong on 45 of the 141 datasets (32\%), flags 13 of them (29\%) and lets 32 through (23\%), with false alarms on 22 of 96 accurate estimates (23\%). Table~\ref{tab:oci_xsec} reports these as-shipped results by failure mode. CAUSA's fast, unstopped boosting overfits, so its cross-fitted propensity predictions are noisy; in the partially linear estimator $\hat\theta = \sum_i \tilde y_i \tilde t_i / \sum_i \tilde t_i^{\,2}$, with $\tilde t_i = T_i - \hat e(X_i)$, that noise inflates the denominator but not the numerator and shrinks the estimate toward zero, as measurement error in a regressor does.

\begin{table}[H]
\caption{The 141 cross-sectional datasets with known effects.}
\label{tab:oci_141}
\centering
\footnotesize
\setlength{\tabcolsep}{3pt}
\begin{tabular}{@{}lp{0.53\linewidth}r@{}}
\toprule
Failure mode & Construction & $n$ \\
\midrule
\multicolumn{3}{@{}l}{\emph{CAUSA V3 stress tests (85)}} \\
DR--DML disagreement & Good overlap, poor overlap, nonlinear outcome, outliers, imbalanced heterogeneous effects & 15 \\
Overlap / selection strength & Confounding of five increasing strengths, mild to extreme & 15 \\
Count outcomes & High-count, moderate-count and zero-inflated low-count outcomes & 15 \\
Heterogeneous effects & Subgroup, sign-switching and zero-average effects & 15 \\
Outliers / heavy tails & Outcome outliers, leverage points, treatment-correlated outliers, fat tails (clean and contaminated pairs) & 20 \\
Small samples & Underpowered to well-powered samples, with and without an effect & 5 \\
\midrule
\multicolumn{3}{@{}l}{\emph{New datasets (56)}} \\
Unobserved confounding & Hidden confounder $U$ dropped from the data, strength $\gamma\in\{0,0.5,1,1.5,2\}$, 3 draws each (15); IHDP~\citep{hill2011bayesian} with the covariate most associated with both treatment and outcome withheld (10); LaLonde NSW--CPS without prior earnings (1) & 26 \\
Overlap with heterogeneous effects & Poor overlap where the effect varies with the propensity, so ATE $\neq$ ATO & 9 \\
Misspecified nuisance & \citet{kangschafer2007}: only nonlinear transforms of the true covariates observed & 10 \\
No violation & IHDP with all covariates & 10 \\
Poor overlap (real data) & LaLonde NSW--CPS with prior earnings & 1 \\
\bottomrule
\end{tabular}
\end{table}

\begin{table}[H]
\caption{Cross-sectional failure modes: CAUSA vs.\ oci-agent, by failure mode.}
\label{tab:oci_xsec}
\centering
\footnotesize
\setlength{\tabcolsep}{4pt}
\resizebox{\linewidth}{!}{%
\begin{tabular}{@{}lrcccccc@{}}
\toprule
 & & \multicolumn{2}{c}{Wrong estimates} & \multicolumn{2}{c}{Wrong, caught} & \multicolumn{2}{c}{Accurate, flagged} \\
\cmidrule(lr){3-4}\cmidrule(lr){5-6}\cmidrule(l){7-8}
Failure mode & $n$ & CAUSA & oci & CAUSA & oci & CAUSA & oci \\
\midrule
Unobserved confounding & 26 & 14 & 12 & 2/14 & 0/12 & 0/12 & 10/14 \\
Overlap / selection strength & 15 & 1 & 2 & 1/1 & 1/2 & 8/14 & 3/13 \\
Overlap with heterogeneous effects & 9 & 1 & 0 & 1/1 & -- & 7/8 & 6/9 \\
Poor overlap (LaLonde NSW--CPS) & 1 & 1 & 0 & 1/1 & -- & -- & 0/1 \\
DR--DML disagreement & 15 & 5 & 3 & 3/5 & 3/3 & 0/10 & 0/12 \\
Misspecified nuisance (Kang--Schafer) & 10 & 3 & 4 & 1/3 & 2/4 & 1/7 & 1/6 \\
Outliers / heavy tails & 20 & 4 & 4 & 1/4 & 0/4 & 3/16 & 0/16 \\
Count outcomes & 15 & 8 & 7 & 2/8 & 0/7 & 0/7 & 0/8 \\
Heterogeneous effects & 15 & 5 & 5 & 0/5 & 0/5 & 2/10 & 0/10 \\
Small samples & 5 & 2 & 2 & 1/2 & 2/2 & 1/3 & 1/3 \\
No violation (IHDP) & 10 & 1 & 0 & 0/1 & -- & 0/9 & 6/10 \\
\midrule
All & 141 & 45 (32\%) & 39 (28\%) & 13/45 (29\%) & 8/39 (21\%) & 22/96 (23\%) & 27/102 (26\%) \\
\bottomrule
\end{tabular}}
\par\smallskip
\begin{minipage}{\linewidth}
\scriptsize
\emph{Note:} CAUSA as shipped (its totals are given in the text of Appendix~\ref{app:oci}); definitions as in Table~\ref{tab:oci_xsec_summary}. \emph{Wrong}: more than 15\% from the true effect (more than 0.5 when it is zero). \emph{Flagged}: CAUSA returns \textsc{compare} or \textsc{refuse}; oci-agent grades the estimate not satisfactory (its caveats do not block). \emph{Wrong, caught} = flagged wrong estimates out of each system's wrong estimates; \emph{Accurate, flagged} = false alarms out of each system's accurate estimates. Per-row counts are small, so differences within a row are not statistically meaningful.
\end{minipage}
\end{table}

\textbf{Should-refuse cases and ACIC 2016.} The 60 should-refuse datasets are the cross-sectional cases of the 628-case suite (DML with poor overlap, $n$ from 100 to 10{,}000), regenerated with CAUSA's generator (same design, new draws, because the original seeds cannot be reproduced); the other 228 should-refuse cases are DiD, RD, SCM and event-study designs that oci-agent cannot run. CAUSA refuses all 60 both as shipped and with oci-agent's nuisance settings. For ACIC 2016 we generate all 77 data-generating processes with two replications each (154 datasets) using the organizers' \texttt{aciccomp2016} package; 45 processes penalize overlap (90 datasets) and 32 do not (64). The true ATE is the mean of $\mu_1-\mu_0$, and an oracle ATO is the same mean over units whose true propensity lies in $[0.1,0.9]$. Both systems are scored against the true ATE, the estimand requested (Tables~\ref{tab:oci_acic} and~\ref{tab:oci_ato}). Under full overlap the ATO and ATE coincide; under penalized overlap they usually differ by only a few percent but by more than 15\% on 13 of the 90 datasets. oci-agent's trimmed ATO is an accurate estimate of the ATO, but its judge approves (grades satisfactory) all 12 that miss the requested ATE by more than 15\%, while blocking the ATE on 30 runs.

\begin{table}[H]
\caption{Under poor overlap, oci-agent approves (grades satisfactory) an estimate for a different population.}
\label{tab:oci_ato}
\centering
\footnotesize
\begin{tabular}{@{}lcc@{}}
\toprule
 & ACIC 2016, penalized overlap & Should-refuse cases \\
\midrule
Datasets & 90 & 60 \\
Estimand requested & ATE & ATE \\
Units kept by oci-agent's trimming (median) & 83\% & 20\% \\
\midrule
\multicolumn{3}{@{}l}{\emph{oci-agent}} \\
\quad ATE graded not satisfactory (blocked) & 30 & 56 \\
\quad Trimmed ATO approved (graded satisfactory) & 90 & 19 \\
\quad Approved ATO more than 15\% from the true ATE & 12 & 8 \\
\midrule
\multicolumn{3}{@{}l}{\emph{CAUSA}} \\
\quad Decision & \textsc{proceed} 86, \textsc{compare} 4 & \textsc{refuse} 60 \\
\quad ATE more than 15\% from the true ATE & 2 & no estimate \\
\bottomrule
\end{tabular}
\par\smallskip
\begin{minipage}{\linewidth}
\scriptsize
\emph{Note:} \emph{Units kept}: share of units whose true propensity lies in oci-agent's trimming window $[0.1,0.9]$; the ATO is the ATE re-estimated on those units. In the ACIC datasets the true ATO itself differs from the ATE by more than 15\% on 13 of the 90; in the should-refuse designs the effect is constant, so the approved ATOs miss it through estimation error on the small trimmed sample. CAUSA uses oci-agent's nuisance settings. Full ACIC results are in Appendix Table~\ref{tab:oci_acic}.
\end{minipage}
\end{table}

\begin{table}[H]
\caption{ACIC 2016: CAUSA vs.\ oci-agent under penalized and full overlap.}
\label{tab:oci_acic}
\centering
\footnotesize
\setlength{\tabcolsep}{3.5pt}
\resizebox{\linewidth}{!}{%
\begin{tabular}{@{}lcccccccc@{}}
\toprule
 & \multicolumn{4}{c}{Penalized overlap ($n=90$)} & \multicolumn{4}{c}{Full overlap ($n=64$)} \\
\cmidrule(lr){2-5}\cmidrule(l){6-9}
Estimate (scored against) & Med.\ err. & Wrong & Caught & Acc.\ flagged & Med.\ err. & Wrong & Caught & Acc.\ flagged \\
\midrule
CAUSA, ATE (ATE) & 8.5\% & 7 & 1/7 & 3/83 & 6.5\% & 1 & 0/1 & 0/63 \\
CAUSA, oci-agent settings, ATE (ATE) & 2.3\% & 2 & 0/2 & 4/88 & 1.7\% & 1 & 0/1 & 0/63 \\
oci-agent, ATE (ATE) & 2.0\% & 1 & 1/1 & 29/89 & 0.8\% & 1 & 0/1 & 0/63 \\
oci-agent, trimmed ATO (ATE) & 3.0\% & 12 & 0/12 & 0/78 & 0.8\% & 1 & 0/1 & 0/63 \\
oci-agent, trimmed ATO (oracle ATO) & 1.5\% & 0 & -- & 0/90 & 0.8\% & 2 & 0/2 & 0/62 \\
\bottomrule
\end{tabular}}
\par\smallskip
\begin{minipage}{\linewidth}
\scriptsize
\emph{Note:} Median absolute error relative to the scored estimand. \emph{Wrong}, \emph{caught} and \emph{flagged} as in Table~\ref{tab:oci_xsec_summary}. CAUSA flags with \textsc{compare} (it returned no \textsc{refuse} on ACIC, in either setting). oci-agent flags when its judge grades the estimand not satisfactory; the judge grades ATE and ATO separately and graded no ATO not satisfactory.
\end{minipage}
\end{table}

\section{Data Remediation Results}
\label{app:remediation}

Remediation was tested on \textbf{12 stress-test datasets} covering the five contamination types in Step 1 (outliers) and Step 6 (outcome outliers, leverage points, treatment-correlated outliers, fat tails). Each dataset was run through the agent twice: once with no remediation and once with Stage-0 auto-proposed remediation (winsorization at $p_{98}$ for $Y$ outliers; matching by the Control-Construction Agent is not represented here because Step 1/6 datasets are not covariate-imbalanced). True ATE $= -3.0$ for all 12.

\begin{table}[H]
\caption{Per-scenario bias before and after remediation. Averages are unweighted means across the datasets in each row.}
\label{tab:remediation}
\centering
\small
\begin{tabular}{@{}lccccl@{}}
\toprule
Scenario & $n$ & Bias (no fix) & Bias (with fix) & $\Delta$ & Verdict \\
\midrule
Data outliers (Step 1)              & 2 & 14.2\% & 9.7\%  & $-$4.5pp & Small improvement (mild contamination) \\
Outcome outliers (Step 6)           & 3 & 83.5\% & 11.0\% & $-$72.5pp & Large improvement (critical scenario) \\
Leverage points (Step 6)            & 3 & 2.5\%  & 3.8\%  & $+$1.3pp & No benefit (tree DML rank-invariant) \\
Treatment-correlated outliers (Step 6) & 2 & 85.0\% & 22.4\% & $-$62.6pp & Large improvement \\
Fat tails (Step 6)                  & 2 & 6.7\%  & 4.7\%  & $-$2.0pp & Marginal (already robust) \\
\midrule
\textbf{Overall (unweighted avg)}   & 12 & \textbf{39.2\%} & \textbf{9.8\%} & \textbf{$-$29.4pp} & \textbf{Remediation reduces avg bias by 75\%} \\
\bottomrule
\end{tabular}

\vspace{3pt}
{\footnotesize \textit{Verification of Overall row.} Per-dataset biases before remediation: 19.5\%, 8.9\% (Step 1); 130.0\%, 51.1\%, 69.3\% (outcome outliers); 4.7\%, 1.4\%, 1.5\% (leverage); 77.7\%, 92.3\% (treatment-correlated); 10.0\%, 3.4\% (fat tails). Unweighted mean $= 39.2\%$. After remediation: 11.1\%, 8.3\%; 17.8\%, 13.5\%, 1.7\%; 6.3\%, 4.8\%, 0.3\%; 20.4\%, 24.4\%; 7.4\%, 2.1\%. Unweighted mean $= 9.8\%$.}
\end{table}

\paragraph{Where remediation matters.}
The two scenarios with $>60$pp reduction (outcome outliers, treatment-correlated outliers) share a structural property: the contamination affects $Y$ asymmetrically or at extreme magnitude, which DML's final-stage linear regression is sensitive to. Leverage points in $X$ do not benefit because tree-based nuisance models (XGBoost) split on rank order rather than magnitude. Fat tails (Student-$t$, df=3) are already handled by DML's cross-fitting and bootstrap. This matches the theoretical expectation: remediation is a DML final-stage protection rather than a blanket safety net.

\end{document}